\documentclass[preprint,11pt,authoryear]{elsarticle}
\usepackage{amsmath,amssymb,amsthm,mathtools}
\usepackage{booktabs,longtable,array,tabularx}
\usepackage{graphicx,microtype,placeins,xcolor,float,needspace}
\usepackage{pgfplots}
\usetikzlibrary{arrows.meta,calc}
\usepackage{lineno}
\usepgfplotslibrary{groupplots}
\pgfplotsset{compat=1.18}
\usepackage{xurl}
\usepackage[nohyperlinks]{acronym}
\newacro{ReLU}[ReLU]{rectified linear unit}
\newacro{GELU}[GELU]{Gaussian error linear unit}
\newacro{CNN}[CNN]{convolutional neural network}
\newacro{MLP}[MLP]{multilayer perceptron}
\newacro{NLP}[NLP]{natural language processing}
\newacro{RL}[RL]{reinforcement learning}
\newacro{ViT}[ViT]{vision transformer}
\newacro{ASHA}[ASHA]{asynchronous successive halving algorithm}
\newacro{BOHB}[BOHB]{Bayesian optimization and Hyperband}
\newacro{LC-PFN}[LC-PFN]{learning-curve prior-data fitted network}
\newacro{PPO}[PPO]{proximal policy optimization}
\newacro{DQN}[DQN]{deep Q-network}
\newacro{SAC}[SAC]{soft actor--critic}
\newacro{CVaR}[CVaR]{conditional value at risk}
\newacro{LR}[LR]{learning rate}
\newacro{WD}[WD]{weight decay}
\newacro{BS}[BS]{batch size}
\usepackage[colorlinks=true,linkcolor=blue!45!black,citecolor=blue!45!black,urlcolor=blue!45!black]{hyperref}
\usepackage{etoolbox}
\AtBeginEnvironment{table}{\setlength{\belowcaptionskip}{5pt}}
\newtheorem{theorem}{Theorem}
\newtheorem{proposition}[theorem]{Proposition}
\newtheorem{lemma}[theorem]{Lemma}
\newtheorem{definition}[theorem]{Definition}

\theoremstyle{remark}
\newcommand{\E}{\mathbb E}\newcommand{\R}{\mathbb R}
\newcommand{\1}{\mathbf 1}\newcommand{\eps}{\varepsilon}
\newcommand{\Reg}{\mathrm{Reg}}\newcommand{\rankop}{\operatorname{rank}}
\newcommand{\Prob}{\mathbb P}
\journal{Neural Networks}
\hypersetup{pdftitle={Reading Activation States for Early Hyperparameter Selection},pdfauthor={Alberto Fernandez-Hernandez et al.}}
\begin{document}
\begin{frontmatter}

\title{Reading Activation States for Early Hyperparameter Selection}
\author[upv]{Alberto Fern\'andez-Hern\'andez\corref{corresponding}}
\ead{a.fernandez@upv.es}
\author[upv]{Jose I. Mestre}
\ead{jimesmir@upv.es}
\author[upv]{Cristian P\'erez-Corral}
\ead{cpercor@upv.es}
\author[uji]{Manuel F. Dolz}
\ead{dolzm@uji.es}
\author[upv]{Enrique S. Quintana-Ort\'i}
\ead{quintana@disca.upv.es}
\cortext[corresponding]{Corresponding author.}
\address[upv]{Universitat Polit\`ecnica de Val\`encia, Spain}
\address[uji]{Universitat Jaume I de Castell\'on, Spain}

\begin{abstract}
When choosing learning rates and regularization strengths, a limited training budget may allow only a few candidate runs to finish. We study how to choose which runs to continue using measurements collected early in training. Our rule combines early task evaluation with information about how activation states vary across inputs. For each monitored hidden unit, we count how often its response is positive and how often it is nonpositive across inputs. We use the less frequent state to quantify variation, average within each monitored layer or block, and take the geometric mean across modules, $G$. We establish its state-variation interpretation and conditions under which this variation supports useful local output corrections. The selector ranks candidates by early evaluation and adds, with weight $1/2$, their rank by $G$ (higher $G$ ranks better). On 1,104 completed runs across 23 experiments and five learning families, we compare early choices with the best configurations available after full training. Across 368 decisions, the rule reduces mean selection regret by 27.40\%, from 3.91\% to 2.84\% of the candidate-objective range. Average regret in the worst 25\% and 5\% of decisions falls by 27.53\% and 25.34\%, respectively.
\end{abstract}
\end{frontmatter}

\section{Introduction}
Suppose we can start training with several learning rates and weight decays for a short time, but can afford to finish only a few of the resulting neural-network training runs. Which runs should we keep? A natural strategy is to train every candidate briefly and continue those with the lowest evaluation loss. A configuration with a low evaluation loss early in training may be overtaken by another configuration before training ends. We study whether the network's internal activations can improve this early choice, using information already available from its early forward passes.

The idea starts with a simple observation. Hold a network fixed and present different inputs. A hidden response may be positive for some inputs and nonpositive for others. For a \ac{ReLU}, these are its active and inactive branches. A unit that uses both branches distinguishes inputs at the level of its activation state; a unit that stays on one branch has a constant state on those inputs. We measure this behavior in each monitored layer or block, called a \emph{module}, and combine the module measurements into one scalar, \emph{geometric utilization} $G$. The question is whether $G$ helps choose which runs to continue when used alongside early task evaluation.

This measurement builds on our earlier activation-state indicators (\citealp{fernandez2025oui,fernandez2026ppo}), discussed in Section~\ref{sec:related}. We keep their coordinate statistic; the contributions here are the geometric aggregate and its analysis, the selection rule and its evaluation against completed runs.

Our contributions follow three questions.
\begin{enumerate}
\item \emph{What does $G$ measure?} We define the geometric mean of module utilizations and relate it to the mistakes made by replacing input-dependent activation states with one fixed state per coordinate. $G$ rewards both the level of utilization and its distribution across the monitored modules.
\item \emph{Why can this internal variation matter?} For \ac{ReLU} networks, we identify conditions under which utilized units supply output adjustments that differ across inputs and can reduce a local squared-error objective.
\item \emph{Does it improve early selection?} We combine early evaluation rank with a half-weight rank favoring higher $G$ and test the same rule on 23 experiments. Comparisons include optimized diagnostic controls, learning-curve prediction and repeated continuation decisions inside resource-allocation methods. Across 368 continuation decisions on 1,104 completed runs, adding $G$ lowers mean regret and the average regret of the worst decisions.
\end{enumerate}

Evaluation loss and $G$ answer different questions. Loss tells us how well the network predicts at the current checkpoint. $G$ tells us how widely its monitored responses use different states for different inputs. For this variation to help learning, it must reach the output, provide distinct ways to change predictions and match the errors that remain to be corrected. The theory makes these requirements explicit. The experiments then test whether this inexpensive state information adds value to evaluation.

The article follows the same sequence of questions. Section~\ref{sec:related} explains how this approach relates to existing selection methods and network diagnostics. Section~\ref{sec:theory-new} defines utilization and $G$, then connects state variation to local output adjustments. Section~\ref{sec:computation-new} explains how to measure $G$ and use it to choose runs. Section~\ref{sec:experiments-new} evaluates these choices and their robustness. The final discussion brings together what the theory explains and what the experiments establish. The appendices provide the corresponding proofs, measurement details, training protocols and extended results.

\section{Related work}\label{sec:related}
Our approach connects three lines of work: methods that decide which runs to continue, diagnostics that inspect a network's internal representations, and analyses of how parameter changes can improve its predictions. The first supplies the selection methods we compare with; the other two help explain the information supplied by $G$.
\paragraph{Resource allocation and learning-curve prediction}
Hyperband (\citealp{li2018hyperband}) starts groups of candidates with different initial training budgets, then continues a smaller number at increasing budgets. The \ac{ASHA} (\citealp{li2020asha}) makes these continuation decisions asynchronously as runs reach specified checkpoints. Both build on successive halving (\citealp{karnin2013sh,jamieson2016sh}), which repeatedly discards the worse part of the candidates, and both need a score for deciding which runs to promote. We keep their allocation procedures and add $G$ to the evaluation-based score. Paired replays use the same initial candidates and random streams, so their outcome differences measure the effect of changing the promotion score.

Bayesian optimization (\citealp{snoek2012practical}) and the tree-structured Parzen estimator (TPE; \citealp{bergstra2011tpe}) guide proposals using observed outcomes. The \ac{BOHB} method (\citealp{falkner2018bohb}) combines model-based proposals with multi-fidelity allocation. Learning-curve extrapolation (\citealp{domhan2015speeding}), Bayesian neural-network curve prediction (\citealp{klein2017freeze}), and prior-data fitted networks (\citealp{adriaensen2023lcpfn}) estimate later performance from prefixes. Freeze--thaw Bayesian optimization (\citealp{swersky2014freeze}), its in-context variant (\citealp{rakotoarison2024ifbo}) and DyHPO (\citealp{wistuba2022dyhpo}) use learning-curve models to decide which runs to continue, and population-based training (\citealp{jaderberg2017pbt}) instead adapts hyperparameters during training. These methods define the allocation policy itself; the score studied here can be consumed by any such policy, which is why we evaluate it inside fixed allocation procedures rather than against each of them. The \acs{BOHB}-style comparison here pairs finite-grid proposal streams and varies their promotion score, isolating the structural contribution at the allocation stage. Median stopping (\citealp{golovin2017vizier}), DEHB (\citealp{awad2021dehb}), learning-curve ranking (\citealp{wistuba2020learning}) and performance prediction (\citealp{baker2018accelerating}) are further allocation or prediction rules that could consume the same score. Tabular and surrogate benchmarks such as LCBench (\citealp{zimmer2021lcbench}), YAHPO Gym (\citealp{pfisterer2022yahpo}) and JAHS-Bench-201 (\citealp{bansal2022jahs}) record learning curves but not activation states, which is why we evaluate on completed runs with recorded activations.

\paragraph{Representation diagnostics and activation geometry}
HRank (\citealp{lin2020hrank}) uses feature-map rank for filter pruning. RankMe (\citealp{garrido2023rankme}) uses effective representation rank for model assessment and hyperparameter selection. NASWOT (\citealp{mellor2021naswot}) uses activation-pattern agreement for training-free architecture scoring. Dormant-neuron (\citealp{sokar2023dormant}) and dying-\ac{ReLU} (\citealp{lu2020dying}) analyses flag units that stay inactive. Such units have zero utilization in our sense, but so do units that are always active, and $G$ measures the balance of states across modules rather than counting inactive units; the sparsity control is our closest operational analogue. Zero-cost proxies (\citealp{abdelfattah2021zerocost}), spectral weight diagnostics (\citealp{martin2021predicting}) and neural capacitance (\citealp{jiang2024capacitance}) likewise score networks from internal quantities without full training. We compare $G$ with the recorded fraction of zero or near-zero activation entries and with the effective rank of the recorded representations. Each comparison uses candidates with the required measurements, as specified in Section~\ref{sec:competitive-new}. Geometric utilization supplies a complementary view: the joint level and balance of marginal threshold occupancy across modules.

Linear-region analyses by \citet{montufar2014regions}, \citet{raghu2017expressive}, and \citet{hanin2019regions} characterize the piecewise-affine structure of \ac{ReLU} networks. Activation-pattern analysis (\citealp{hartmann2021patterns}) studies how joint patterns are distributed over training. Signal propagation (\citealp{schoenholz2017deep}) and dynamical isometry (\citealp{pennington2017dynamical}) study how signals and derivatives pass through a network. Unlike these analyses, $G$ neither counts linear regions or joint activation patterns nor tracks signal or derivative magnitudes: it measures the marginal state occupancy of each unit, averaged within modules and combined geometrically across them.

\paragraph{Activation-state indicators}
Our measurement builds on earlier activation-state statistics. The Overfitting--Underfitting Indicator compared binary activation patterns between pairs of inputs and was used to locate useful weight-decay regimes in three \ac{CNN} settings (\citealp{fernandez2025oui}). A later batch formulation counted how often each response takes its less frequent state; in a \ac{PPO} study it was averaged over actor and critic layers and screened runs together with early return through conjunction rules (\citealp{fernandez2026ppo}). Related studies report that activation-pattern changes settle earlier than weight-update magnitudes (\citealp{perez2026regime}) and use activation information for client weighting and layerwise weight decay (\citealp{fernandez2026fedoui,fernandez2026ouidecay}). We keep the coordinate statistic but change the aggregation, the decision and the evidence: modules are combined geometrically, a single rank-combination rule selects configurations across five learning families and inside resource-allocation methods, and early choices are judged against completed-run oracles.

\paragraph{Local adaptation and plasticity}
Tangent-kernel analysis (\citealp{jacot2018ntk}) relates the output changes available from small parameter updates to gradient-descent dynamics. Trainability--generalization analysis (\citealp{xiao2020disentangling}) separates optimization conditioning from predictive behavior. Plasticity studies (\citealp{lyle2023plasticity}) examine how readily a trained network can adapt to a task. Our analysis asks a specific local question: when does a unit's use of both activation states guarantee that changing its bias (the additive offset in its preactivation) can adjust outputs differently across inputs? We then determine when a collection of such adjustments can reduce squared error. The completed-run benchmark answers the subsequent empirical question of whether the activation statistic helps select promising runs.

\section{Geometric utilization and input-dependent responsiveness}\label{sec:theory-new}
Before using activation states to select runs, we need to understand what they tell us. We begin with one hidden response and ask whether it is positive for some inputs and nonpositive for others. We average this behavior within each monitored module and then define $G$ across modules. Finally, we study why such variation can matter for learning, namely whether changing a hidden bias can produce different output corrections for different inputs. That last step requires conditions on how hidden responses reach the output and on the errors to be corrected. Appendix~\ref{app:theory-new} provides the proofs; Section~\ref{sec:computation-new} explains the practical rule.

\subsection{Activation states and module utilization}
Consider one hidden unit at one training checkpoint. We hold its weights fixed and record its response to different inputs. The question is whether that response is positive for some inputs and nonpositive for others. We repeat this measurement for each coordinate of a chosen activation tensor. The recorded response is usually the preactivation, before the nonlinearity; Table~\ref{tab:monitored-new} lists the tensors. Such a tensor is a monitored \emph{module}. In an \acs{MLP}, a coordinate is a hidden unit. For a \acs{CNN} tensor of shape $B\times C\times H\times W$, we reshape the responses to $B\times(CHW)$: each row is an image, and each column fixes one channel and one spatial position. We count states across images within each column, then average the coordinate utilizations within the module. Table~\ref{tab:monitored-new} summarizes the monitored tensors and observation axes in each family; Appendix~\ref{app:monitoring-new} lists the exact modules.

\begin{table}[!htb]\centering\small
\caption{Monitored tensors by family. States are counted across the observations (rows) for each coordinate (column). Mixed: the monitored tensors combine non-negative and signed outputs.}
\label{tab:monitored-new}
\begin{tabularx}{\linewidth}{@{}l>{\raggedright\arraybackslash}X>{\raggedright\arraybackslash}p{.22\linewidth}>{\raggedright\arraybackslash}p{.24\linewidth}@{}}
\toprule
Family & Recorded tensor & Values & Observations \\
\midrule
\acs{MLP} & hidden linear outputs (pre-\acs{ReLU}) & signed & training examples \\
\acs{CNN} & block and pooling outputs & ${\ge}0$ in C1; mixed in C2 and C4; signed in C3 & training images \\
\acs{ViT} & feed-forward expansion (pre-activation) & signed & training images \\
\acs{NLP} & feed-forward expansion (pre-activation) & signed & valid training tokens \\
\acs{RL} & policy linear/convolutional outputs & signed & rollouts (R1--R2); probe (R3--R6) \\
\bottomrule
\end{tabularx}
\end{table}

Index the $L$ monitored modules by $\ell=1,\ldots,L$. Let $z_{\ell j}(x)$ be coordinate $j$ of module $\ell$, with $n_\ell$ coordinates, and let $X\sim P$ be a network input drawn from an input distribution $P$ (an observation in \acs{RL}, that is, an environment state). Its binary state and positive-state probability are
\[
g_{\ell j}(x)=\1\{z_{\ell j}(x)>0\},\qquad
p_{\ell j}=\int g_{\ell j}(x)\,dP(x).
\]
$P$ specifies how inputs are sampled. For $X\sim P$, the indicator $g_{\ell j}(X)$ is a Bernoulli random variable: it equals one when the response is positive and zero otherwise. Its success probability is $p_{\ell j}=\Prob(z_{\ell j}(X)>0)$. For a \ac{ReLU} preactivation, these states select the active and inactive branches. For a smooth activation or a block output, they describe the sign of the recorded tensor. When the tensor is non-negative, as for the post-\ac{ReLU} block outputs of C1 (ResNet-34; Appendix~\ref{app:architectures-new}), the nonpositive state is an exact zero and utilization becomes a frequency of zero versus nonzero responses. It is nevertheless not a sparsity measure. Sparsity averages the fraction of zero entries and rewards fewer zeros, whereas the coordinate utilization $u_{\ell j}$ of Definition~\ref{def:utilization-new} vanishes both for a unit that is always zero and for one that is never zero, and is largest for an even split; $G$ also combines modules geometrically instead of pooling entries. Empirically, the optimized sparsity control reaches mean regret $3.68\%$ versus $3.10\%$ for $G$ on the same 17 tasks (Section~\ref{sec:competitive-new}). Using a fixed set of inputs and giving each equal probability makes the same definition an empirical measurement.

Suppose a coordinate is positive on two of ten inputs and nonpositive on the other eight. Its less frequent state occurs on $2/10$ of the inputs, giving utilization $2(2/10)=0.4$. This also has a fixed-state interpretation: always assigning zero disagrees with two observed states, whereas always assigning one disagrees with eight. The better constant choice therefore has mismatch rate $0.2$. The factor two gives a scale from zero for a constant state to one for an equal split between states. This measures variation across inputs at fixed weights, rather than a count of changes between training steps.

\begin{definition}[Module utilization]\label{def:utilization-new}
For $\psi(p)=2\min(p,1-p)$, define
\[
u_{\ell j}=\psi(p_{\ell j}),\qquad
U_\ell=\frac1{n_\ell}\sum_{j=1}^{n_\ell}u_{\ell j},
\qquad U=(U_1,\ldots,U_L)\in[0,1]^L.
\]
Here $n_\ell$ counts the monitored coordinates in module $\ell$.
\end{definition}

A module's $U_\ell$ averages the coordinate utilizations. Each coordinate has its own more frequent state: one unit can be assigned zero and another one. This mismatch concerns activation states, whereas task loss concerns prediction errors. A zero value can describe an always-positive response as well as an always-nonpositive one.

A binary state with positive-state probability $p$ has variance $p(1-p)$. This is zero for a constant state and reaches $1/4$ when both states are equally likely. Lemma~\ref{prop:variation-new} relates utilization to this variance and to the probability that two independent inputs produce different states. The vector $c$ in its definition assigns one fixed binary state to each coordinate, and the minimization chooses whichever state makes fewer mistakes there.

\begin{lemma}[Input dependence and variation]\label{prop:variation-new}\label{prop:separation-new}
Let $g_\ell(X)=(g_{\ell j}(X))_{j=1}^{n_\ell}$, let
$\Sigma_\ell=\operatorname{Cov}_P(g_\ell)$, and define $\xi_\ell=\min_{c}\E\|g_\ell(X)-c\|_1/n_\ell$, with $c$ ranging over $\{0,1\}^{n_\ell}$, and $V_\ell=\operatorname{tr}\Sigma_\ell/n_\ell$. Then
\[
\xi_\ell=\frac{U_\ell}{2},\qquad
\frac{U_\ell}{4}\le V_\ell
\le\frac{U_\ell(2-U_\ell)}4\le\frac{U_\ell}{2}.
\]
For independent $X,X'\sim P$, the expected normalized Hamming separation $H_\ell=\E\|g_\ell(X)-g_\ell(X')\|_1/n_\ell$ satisfies $H_\ell=2V_\ell$.
\end{lemma}

Thus $\xi_\ell=U_\ell/2$ says exactly what the ten-input example illustrated. The quantity $V_\ell$ averages $p_{\ell j}(1-p_{\ell j})$ across coordinates. Hamming separation is the fraction of coordinates whose binary states differ between two inputs. The lemma shows that these three summaries of state variation are linked. Appendix~\ref{app:state-variation} proves the identities and bounds.

There is a further distinction between how much states vary and whether different units vary in different ways. Ten units that all copy the same balanced binary pattern have utilization one. Ten independent balanced patterns also have utilization one, but can distinguish inputs in more ways. Utilization does not distinguish these two cases; the diversity condition in Theorem~\ref{thm:adaptation-new} below states this additional requirement explicitly.

\subsection{Geometric utilization across modules}
We now have one number per module. A network could have all its modules at utilization $0.5$, or combine modules with values as different as $0.1$ and $0.9$. Their arithmetic averages can be equal, even though the second network has a much less utilized module. The geometric mean rewards high values across modules while giving low values greater influence; it is our network-level summary.

\begin{definition}[Geometric utilization]\label{def:gm-new}
With numerical constant $\eps=10^{-8}$, the implemented aggregate is
\begin{equation}
G(U)=\exp\left\{\frac1L\sum_{\ell=1}^L\log(U_\ell+\eps)\right\}.
\label{eq:gm-new}
\end{equation}
The population aggregate at $\eps=0$ is denoted $G_0(U)$, with value zero when a module has zero utilization.
\end{definition}

To illustrate the definition, consider two modules and set $\eps=0$, so that $G_0=\sqrt{U_1U_2}$. Profiles $(0.05,0.05)$, $(0.1,0.9)$ and $(0.5,0.5)$ therefore give $G_0=0.05$, $0.30$ and $0.50$. The last two have arithmetic mean $0.5$, but $G$ favors the more balanced profile. Increasing either module's utilization increases $G$. At a fixed arithmetic mean, bringing unequal values closer together also increases $G$. These are the two features summarized by the geometric mean: utilization level and balance across the specified modules.

The fixed-state mismatch provides another way to read the same number. Since each module's mismatch rate is $\xi_\ell=U_\ell/2$, its geometric average is exactly $G_0/2$. The binary-variance bounds carry over in the same way:
\[
\left(\prod_\ell\xi_\ell\right)^{1/L}=\frac{G_0(U)}2,\qquad
\frac{G_0(U)}4\le\left(\prod_\ell V_\ell\right)^{1/L}\le\frac{G_0(U)}2.
\]
Hence a larger $G$ means a larger geometric-average mismatch when input-dependent states are replaced with fixed states. Appendix~\ref{app:distributed-new}, including Proposition~\ref{prop:floor-new}, gives its balance properties and bounds on low-utilization modules. Appendix~\ref{app:aggregation-new}, Table~\ref{tab:utilization-new}, compares alternative summaries.

\subsection{From state variation to usable output adjustments}\label{sec:adaptation-new}
This subsection gives a local interpretation of $U$; its conditions are measured in the controlled study of Section~\ref{sec:mechanism-new}.
Varying activation states matter for learning because they can let one parameter change affect different inputs differently. Take $f(x)=3\max(0,z(x))$, where the preactivation $z(x)$ is $2$ on one input and $-1$ on another. Increasing the unit's bias by $0.1$ changes its output from $6$ to $6.3$ on the first input and leaves it at zero on the second. The two states provide a selective adjustment. The output weight $3$ carries that change to the prediction; setting it to zero keeps the states but removes their effect on the output.

We first establish when such input-dependent changes reach the output, and then when combinations of them can reduce the current prediction error.

Fix one monitored module $\ell$, containing $n=n_\ell$ \ac{ReLU} units with separately adjustable biases $b_j$. To simplify notation, write $g_j=g_{\ell j}$, $u_j=u_{\ell j}$ and $U=U_\ell=n^{-1}\sum_j u_j$. Let $f_\theta$ denote the scalar network output. With $h_j=\max(0,z_j)$, define
\[
d_j(x)=\frac{\partial f_\theta(x)}{\partial h_j},\qquad
T_j(x)=\frac{\partial f_\theta(x)}{\partial b_j}=g_j(x)d_j(x).
\]
The derivative $d_j$ describes how changing the hidden response $h_j$ affects the prediction. The derivative $T_j$ describes how changing the bias $b_j$ affects it. For \ac{ReLU}, $T_j=g_jd_j$: changing the bias affects the prediction through this unit when the unit is active. In the example above, $d_j=3$, while $T_j$ is three on the active input and zero on the inactive one. For a vector output, we can study a fixed scalar projection. We assume $P(z_j=0)=0$ (the analysis concerns preactivations, not recorded post-\acs{ReLU} outputs such as those of C1), almost-sure existence of the derivatives and finite second moments of $T_j$, with other parameters fixed. Centering $T_j$ by subtracting its mean separates changes that vary across inputs from a common shift of every prediction.

Proposition~\ref{prop:response-new} bounds this input-dependent output variation. The constant $a^2$ bounds $\E[d_j^2\mid g_j=1]$ from below: it quantifies how strongly changing the hidden response affects the output when the unit is active.

\begin{proposition}[A gate supplies an input-dependent adjustment]\label{prop:response-new}
For $0<p_j<1$, put $\bar d_j=\E[d_j\mid g_j=1]$ and
$\varsigma_j^2=\operatorname{Var}(d_j\mid g_j=1)$. Then
\[
\operatorname{Var}(T_j)=p_j\varsigma_j^2+p_j(1-p_j)\bar d_j^2
\ge p_j(1-p_j)\E[d_j^2\mid g_j=1].
\]
If $\E[d_j^2\mid g_j=1]\ge a^2>0$ on the nonconstant coordinates, then $n^{-1}\sum_j\operatorname{Var}(T_j)\ge a^2U/4$.
\end{proposition}

At the same lower bound on $\E[d_j^2\mid g_j=1]$, larger $U$ gives a larger lower bound on output-response variation. For a final hidden \ac{ReLU} layer, $d_j$ is just its fixed output weight $w_j$, and $\operatorname{Var}(T_j)=w_j^2u_j(2-u_j)/4$. Both factors matter: a unit must vary across inputs and its changes must reach the output. Appendix~\ref{app:auxiliary-proofs-new} proves the proposition.

We next ask whether these changes can correct a prediction error. Write $r(x)$ for target minus prediction, with its mean subtracted; a free output intercept handles the common error shift. Bias displacements $\beta_j$ give the local correction $\sum_j\beta_j\phi_j$, where $\phi_j=T_j-\E T_j$.

The theorem fits the correction $\phi^\top\beta$ to $r$ by minimizing $\mathcal L(\beta)=\tfrac12\E[(r-\phi^\top\beta)^2]$ over the units whose utilization is at least half the module average. The matrix $Q=\E[\phi\phi^\top]$ describes how distinct their responses are, and $\zeta=\E[\phi r]$ how well they align with the error.

\begin{theorem}[Local bias adaptation on utilized units]\label{thm:adaptation-new}
Consider the \ac{ReLU} module above, with $U>0$, and define
$\mathcal I=\{j:u_j\ge U/2\}$, of size $m$. On this set assume the bound $\E[d_j^2\mid g_j=1]\ge a^2>0$ from Proposition~\ref{prop:response-new}.
Let $\phi_j=T_j-\E T_j$, $Q=\E[\phi\phi^\top]$ on $\mathcal I$, and $D=\operatorname{diag}(Q_{jj})$. Suppose
$\sigma_{\min}(D^{-1/2}QD^{-1/2})\ge\kappa>0$, where $\sigma_{\min}$ and $\sigma_{\max}$ denote the smallest and largest eigenvalues (for the symmetric positive semidefinite matrices here, eigenvalues and singular values coincide).
Then
\[
m\ge\frac{nU}{2-U},\qquad
\sigma_{\min}(Q)\ge\mu:=\frac{\kappa a^2U}{8}.
\]
For a centered, square-integrable target residual $r$, define
\[
\mathcal L(\beta)=\tfrac12\E(r-\phi^\top\beta)^2,\qquad
\mathcal L_\star=\min_{\beta\in\R^m}\mathcal L(\beta).
\]
With $\zeta=\E[\phi r]$, gradient descent takes the step $\beta_{t+1}=\beta_t+\eta(\zeta-Q\beta_t)$. For $0<\eta\le1/\sigma_{\max}(Q)$, it obeys
\[
\mathcal L(\beta_t)-\mathcal L_\star
\le(1-\eta\mu)^{2t}
\{\mathcal L(\beta_0)-\mathcal L_\star\}.
\]
Its attainable improvement from $\beta_0=0$ is
$\mathcal L(0)-\mathcal L_\star=\tfrac12\zeta^\top Q^{-1}\zeta$.
\end{theorem}

The result has three parts. If $U=0.8$, at least two thirds of the units have utilization at least $0.4$: high average utilization guarantees a substantial group of varying units. The bound on $\E[d_j^2\mid g_j=1]$ and the diversity condition make the local fitting problem on that group sufficiently curved for gradient descent to converge at the stated rate. Finally, $\zeta^\top Q^{-1}\zeta/2$ is the amount of error that this group can remove. If $\zeta=0$, the available responses are orthogonal to the error and the attainable improvement is zero. Comparing rates across networks therefore requires common bounds on $\E[d_j^2\mid g_j=1]$ and on conditioning, and a common admissible step. The proof is in Appendix~\ref{app:auxiliary-proofs-new}.

For $L$ modules meeting the theorem's conditions, let $m_\ell$ denote their selected-set sizes and $\mu_\ell=\kappa_\ell a_\ell^2U_\ell/8$. Then
\[
\left(\prod_\ell\frac{m_\ell}{n_\ell}\right)^{1/L}\ge\frac{G_0(U)}2,
\qquad
\left(\prod_\ell\mu_\ell\right)^{1/L}
=\frac{G_0(U)}8\left(\prod_\ell\kappa_\ell a_\ell^2\right)^{1/L}.
\]
These identities connect the network summary $G$ to the preceding module results. Its unregularized value $G_0$ lower-bounds the geometric-average fraction of selected units and appears as a factor in the geometric-average curvature bound. Each statement concerns adjusting one module with the surrounding network fixed. Appendix~\ref{app:auxiliary-proofs-new} gives the aggregation steps and examples satisfying the conditioning assumption.

The theorem is stated for \ac{ReLU} units, whereas most benchmark architectures use smooth activations such as \ac{GELU} or SiLU, for which a nonpositive response still reacts to its bias. The same argument applies under a different hypothesis. If the mean bias sensitivity differs by at least $a$ between the positive and nonpositive states, then $\operatorname{Var}(T_j)\ge a^2u_j/4$, and the conclusions of Theorem~\ref{thm:adaptation-new} hold unchanged (Appendix~\ref{app:smooth-new}, Proposition~\ref{prop:contrast-new}). For a final hidden \ac{GELU} or SiLU unit with symmetric preactivations, this contrast is nonzero whenever its output weight is nonzero; for Tanh under the same symmetry it vanishes. On $B$ fixed observations, centered response vectors have rank at most $B-1$, so the selected-set conditioning requires $m\le B-1$. In the benchmark this fails for wide modules observed on a training batch: a 2,048-unit layer observed on $B=256$ inputs violates it once $U$ exceeds about $0.22$, and convolutional biases are shared across positions. The conditions are therefore verified only in the controlled study of Section~\ref{sec:mechanism-new}, and we use the theory to interpret what $G$ measures rather than to explain the selection gains. For shared convolutional biases and other monitored tensors, the parameter-to-output response must be specified accordingly.

Section~\ref{sec:mechanism-new} measures this chain in small trained networks. For the early selector, we use the inexpensive utilization measurement alongside evaluation loss: $G$ describes internal state variation, while evaluation describes current task performance. The next section makes that combination explicit.

\section{Measuring geometric utilization and selecting configurations}\label{sec:computation-new}
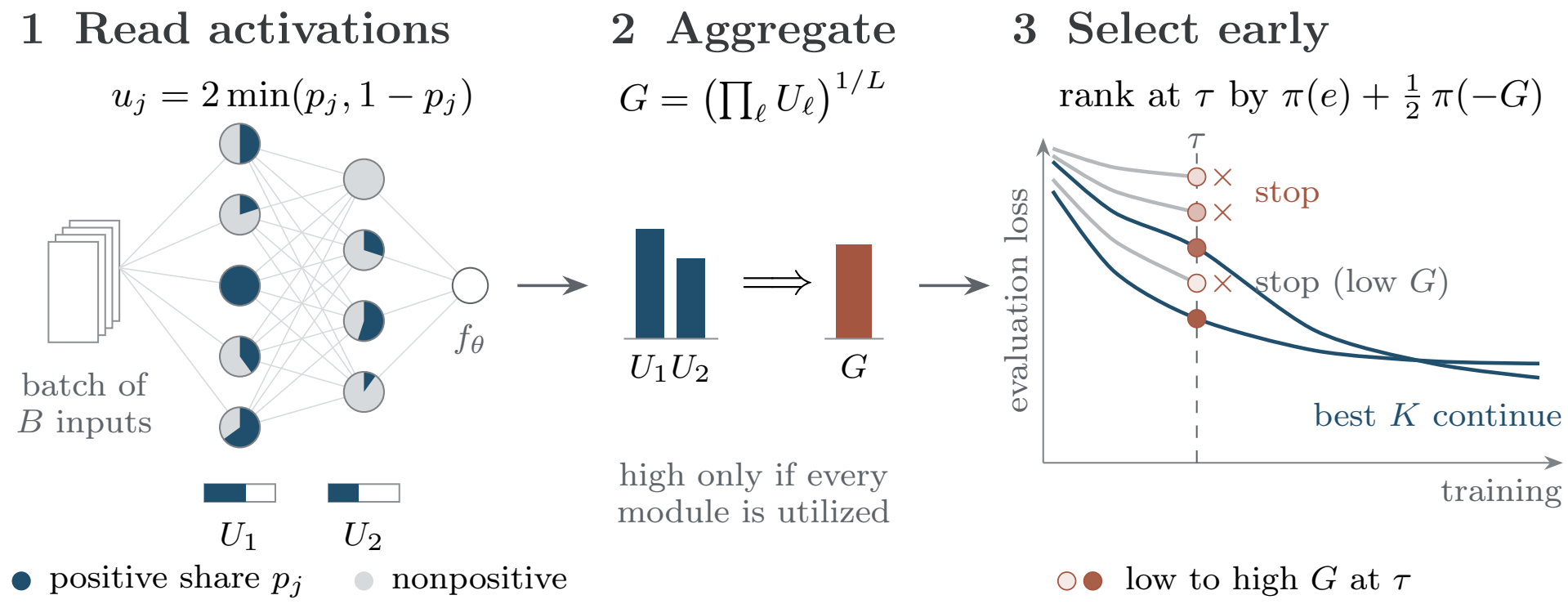
\begin{figure}[!htb]\centering
\begingroup
\definecolor{figureblue}{RGB}{32,79,110}
\definecolor{figuregray}{RGB}{93,99,104}
\definecolor{figurewarm}{RGB}{164,86,64}
\definecolor{figurelight}{RGB}{214,218,221}
\newcommand{\actunit}[3]{
  \fill[figurelight] (#1,#2) circle (0.17);
  \ifdim #3pt>0pt
    \fill[figureblue] (#1,#2) -- ++(90:0.17) arc (90:{90-360*#3}:0.17) -- cycle;
  \fi
  \draw[figuregray!80,line width=0.4pt] (#1,#2) circle (0.17);
}
\resizebox{\linewidth}{!}{%
\begin{tikzpicture}[font=\fontsize{8.5}{10}\selectfont,
  arr/.style={-{Stealth[length=2.2mm]},line width=0.7pt,figuregray},
  ttl/.style={font=\fontsize{10.5}{12}\selectfont\bfseries,text=figuregray!60!black,anchor=base west},
  sm/.style={font=\fontsize{8.5}{10}\selectfont},
  fm/.style={font=\fontsize{9}{11}\selectfont},
  note/.style={font=\fontsize{8.5}{10}\selectfont,text=figuregray}]
\node[ttl] at (-0.5,4.0) {1\;\;Read activations};
\node[fm] at (1.95,3.55) {$u_j=2\min(p_j,1-p_j)$};
\foreach \k in {3,2,1,0}{
  \draw[fill=white,draw=figuregray!70] (-0.12+0.06*\k,1.47+0.06*\k) rectangle ++(0.42,0.85);}
\node[note,align=center,anchor=north] at (0.18,1.35) {batch of\\[-1pt]$B$ inputs};
\def\xa{1.5} \def\xb{2.55} \def\xo{3.45} \def\xin{0.48}
\foreach \ya in {0.75,1.35,1.95,2.55,3.15}{
  \foreach \yb in {1.05,1.65,2.25,2.85}{\draw[figurelight,line width=0.3pt] (\xa,\ya)--(\xb,\yb);}
  \draw[figurelight,line width=0.3pt] (\xin,2.1)--(\xa,\ya);}
\foreach \yb in {1.05,1.65,2.25,2.85}{\draw[figurelight,line width=0.3pt] (\xb,\yb)--(\xo,1.95);}
\actunit{\xa}{3.15}{0.50} \actunit{\xa}{2.55}{0.20} \actunit{\xa}{1.95}{1.00}
\actunit{\xa}{1.35}{0.40} \actunit{\xa}{0.75}{0.65}
\actunit{\xb}{2.85}{0.00} \actunit{\xb}{2.25}{0.30} \actunit{\xb}{1.65}{0.55} \actunit{\xb}{1.05}{0.10}
\draw[fill=white,draw=figuregray] (\xo,1.95) circle (0.15);
\node[note] at (\xo,1.5) {$f_\theta$};
\foreach \x/\u/\name in {\xa/0.58/U_1,\xb/0.425/U_2}{
  \draw[figuregray!70] (\x-0.3,0.12) rectangle (\x+0.3,0.27);
  \fill[figureblue] (\x-0.3,0.12) rectangle ($(\x-0.3,0.27)+(0.6*\u,0)$);
  \node[sm,anchor=north] at (\x,0.08) {$\name$};}
\begin{scope}[shift={(-0.35,-0.55)}]
  \fill[figureblue] (0,0) circle (0.08); \node[sm,anchor=west] at (0.1,0) {positive share $p_j$};
  \fill[figurelight] (2.9,0) circle (0.08); \node[sm,anchor=west] at (3.0,0) {nonpositive};
\end{scope}
\draw[arr] (3.85,1.95) -- (4.45,1.95);
\node[ttl] at (4.5,4.0) {2\;\;Aggregate};
\node[fm] at (5.85,3.55) {$G=\bigl(\prod_{\ell}U_\ell\bigr)^{1/L}$};
\begin{scope}[shift={(4.85,1.5)}]
  \foreach \i/\u in {0/0.58,1/0.425}{
    \fill[figureblue] (0.35*\i,0) rectangle ++(0.24,1.6*\u);
    \node[sm,anchor=north] at (0.35*\i+0.12,0) {$U_{\the\numexpr\i+1\relax}$};}
  \draw[figuregray!70] (-0.1,0)--(0.7,0);
  \node[font=\fontsize{10.5}{12}\selectfont] at (1.2,0.45) {$\Longrightarrow$};
  \fill[figurewarm] (1.7,0) rectangle ++(0.3,1.6*0.497);
  \draw[figuregray!70] (1.6,0)--(2.1,0);
  \node[sm,anchor=north] at (1.85,0) {$G$};
  \node[note,align=center] at (1.0,-1.3) {high only if every\\[-1pt]module is utilized};
\end{scope}
\draw[arr] (7.25,1.95) -- (7.85,1.95);
\node[ttl] at (7.9,4.0) {3\;\;Select early};
\node[fm,anchor=west] at (8.3,3.55) {rank at $\tau$ by $\pi(e)+\tfrac12\,\pi(-G)$};
\begin{scope}[shift={(8.3,0.45)}]
  \draw[figuregray!80,-{Stealth[length=1.6mm]}] (0,0)--(4.4,0) node[note,anchor=north east,inner xsep=0pt] {training};
  \draw[figuregray!80,-{Stealth[length=1.6mm]}] (0,0)--(0,2.75) node[note,pos=0.5,anchor=south,rotate=90] {evaluation loss};
  \def\tc{1.3}
  \draw[dashed,figuregray] (\tc,0)--(\tc,2.62) node[sm,anchor=south,inner sep=1pt] {$\tau$};
  \draw[figureblue,line width=0.9pt] plot[smooth] coordinates {(0.08,2.30)(0.6,1.62)(\tc,1.22)(2.3,0.95)(3.3,0.86)(4.2,0.84)};
  \draw[figureblue,line width=0.9pt] plot[smooth] coordinates {(0.08,2.55)(0.6,2.12)(\tc,1.82)(2.3,1.12)(3.3,0.84)(4.2,0.72)};
  \draw[figuregray!45,line width=0.9pt] plot[smooth] coordinates {(0.08,2.40)(0.6,1.88)(\tc,1.52)};
  \draw[figuregray!45,line width=0.9pt] plot[smooth] coordinates {(0.08,2.60)(0.6,2.30)(\tc,2.12)};
  \draw[figuregray!45,line width=0.9pt] plot[smooth] coordinates {(0.08,2.66)(0.6,2.50)(\tc,2.42)};
  \foreach \y/\g in {1.22/95,1.82/85,1.52/12,2.12/40,2.42/20}{
    \fill[figurewarm!\g!white] (\tc,\y) circle (0.075); \draw[figurewarm,line width=0.35pt] (\tc,\y) circle (0.075);}
  \foreach \y in {1.52,2.12,2.42}{\node[text=figurewarm,font=\fontsize{8.5}{10}\selectfont\bfseries] at (\tc+0.22,\y) {$\times$};}
  \node[note,anchor=west] at (\tc+0.36,1.52) {stop (low $G$)};
  \node[sm,text=figurewarm,anchor=west] at (\tc+0.36,2.27) {stop};
  \node[sm,text=figureblue,anchor=south east,inner xsep=0pt] at (4.4,0.18) {best $K$ continue};
  \begin{scope}[shift={(0.2,-1.0)}]
    \fill[figurewarm!12!white] (0,0) circle (0.075); \draw[figurewarm,line width=0.35pt] (0,0) circle (0.075);
    \fill[figurewarm!95!white] (0.22,0) circle (0.075); \draw[figurewarm,line width=0.35pt] (0.22,0) circle (0.075);
    \node[sm,anchor=west] at (0.36,0) {low to high $G$ at $\tau$};
  \end{scope}
\end{scope}
\end{tikzpicture}}
\endgroup
\caption{Pipeline. (1)~A batch of inputs passes through the network; each coordinate's positive share $p_j$ gives $u_j=2\min(p_j,1-p_j)$, so always-active and never-active units contribute zero, and averaging gives the module utilization $U_\ell$. (2)~The geometric mean $G$ is high only when every module is utilized. (3)~At the prefix $\tau$, runs are ranked by early evaluation plus half the rank of $G$ (dot shading), so a run with lower loss but low $G$ can stop; the best $K$ continue.}
\label{fig:pipeline}
\end{figure}

We now turn $G$ into a decision about training. At an early checkpoint, we count activation states, compute one $G$ value per run (one training of one configuration with one seed) and combine its rank with the rank of early task evaluation. This section specifies each step, including how multiple seeds are combined, which measurements enter the score and what their collection costs. Figure~\ref{fig:pipeline} summarizes the three steps. Appendices~\ref{app:measurement} and~\ref{app:reproduction-new} supply measurement details and reproduction protocols.

\subsection{Computing \texorpdfstring{$U$}{U} and \texorpdfstring{$G$}{G} from observed activations}
To measure a module, present a set of inputs to the network and count positive responses for each coordinate. If there are $B\ge2$ observations (for a training batch, its size), write $n^+_j=\sum_{k=1}^B\1\{z_j(x_k)>0\}$ for coordinate $j$'s positive count. Its negative-or-zero count is $B-n^+_j$. The recorded statistic averages the smaller of these counts, normalized by the most balanced split possible in the observation set:
\begin{equation}
\widehat U_\ell=\frac1{n_\ell}\sum_j\frac{\min(n^+_j,B-n^+_j)}{\lfloor B/2\rfloor}.
\label{eq:implementation-new}
\end{equation}
For an even observation count, this is exactly twice the minority-state fraction used in Section~\ref{sec:theory-new}. Odd counts have a small normalization difference. With five observations, the most balanced split is two versus three, so the recorded utilization is $2/2=1$. Substituting the observed frequency into the population definition instead gives $2(2/5)=0.8$. Define $\omega_B=B/[2\lfloor B/2\rfloor]$ and $\widetilde U=\widehat U/\omega_B$ to distinguish the recorded value from this plug-in estimate. Even batches have $\omega_B=1$; odd batches have $\omega_B=B/(B-1)$. Selection uses the recorded statistic; the population-estimation guarantees use $\widetilde U$.

The observations are those of Table~\ref{tab:monitored-new}: a training batch measures responses on the current augmented inputs, while a fixed probe is a specified observation set passed through the network only for measurement.

Compute $G$ as $\exp\{L^{-1}\sum_\ell\log(\widehat U_\ell+\eps)\}$ with $\eps=10^{-8}$. This avoids a long product and supplies finite log values for zero-containing profiles. The exact zero-epsilon aggregate is zero whenever a module has zero utilization. Appendix~\ref{app:epsilon-new}, Table~\ref{tab:epsilon-new}, checks the numerical constant with the fixed selector.

\subsection{The early selection rule}\label{sec:selector}
Suppose $N$ hyperparameter configurations have each been trained to a fraction $\tau$ of their full budget. We want to choose $K$ of them to finish. A configuration specifies the hyperparameters; its $S$ seeds are repeated runs with that same configuration. We index configurations by $i$ and seeds by $s$. Let $e_i(\tau)$ be their mean early evaluation value, with smaller values always better. Losses already have this direction; rewards are negated. For the structural signal, compute $G$ separately within each run, then average the $S$ values $\gamma_i(\tau)=S^{-1}\sum_{s=1}^SG(\widehat U_{is}(\tau))$. This order keeps $G$ a measurement of each individual network. If two seeds have low utilization in different modules, averaging their module profiles first can conceal both low values. Appendix~\ref{app:averaging} illustrates that difference.

We combine ranks rather than raw values so that the rule applies to losses, rewards and $G$ on different numerical scales. For $N>1$, define $\pi_i(x)=(\rankop_i(x)-1)/(N-1)$: the smallest value gets rank zero, the largest gets rank one, and tied values share their average rank. The fixed score is
\begin{equation}
s_i(\tau)=\pi_i(e(\tau))+\lambda\,\pi_i(-\gamma(\tau)),\qquad\lambda=\tfrac12.\label{eq:primary-new}
\end{equation}
Retain the $K$ configurations with smallest scores, breaking exact ties by a fixed configuration order, so that every decision is reproducible. The first term favors better early evaluation. The second ranks $-\gamma$, so a larger $G$ receives a smaller rank and a better score. The coefficient $\lambda=1/2$ sets how much this information can change the evaluation ordering. It is the shared empirical choice examined in Section~\ref{sec:robustness}.

For example, suppose three configurations A, B and C have evaluation ranks $(0,0.5,1)$ and structural ranks $(1,0,0.5)$. Their scores are $(0.5,0.5,1.25)$. Structural information brings B level with A because B has the highest $G$, while C remains behind. Stable IDs decide the A--B tie. The rule therefore gives $G$ a limited, explicit influence rather than replacing task evaluation.

More generally, write $\pi^G_i=\pi_i(-\gamma)$. If candidate $i$ has better evaluation rank than $j$, then $j$ overtakes it precisely when $\pi_j(e)-\pi_i(e)<(\pi^G_i-\pi^G_j)/2$. Because $\pi^G_i$ lies between zero and one, the structural term changes a score by at most one half. An evaluation-rank advantage greater than one half is therefore preserved.

To reproduce a decision:
\begin{enumerate}
\item Read each signal's latest checkpoint at or before the requested cutoff, using the final monotonic segment of concatenated histories.
\item Compute $G$ per run from its recorded module profile, then average over the same seeds used for the early evaluation value $e_i(\tau)$.
\item Recompute normalized ranks within the available candidate set, apply Eq.~\eqref{eq:primary-new} and retain $K$ candidates with stable ties.
\end{enumerate}
The one-shot benchmark makes this choice once per cutoff. It uses three seeds per configuration and continues all three runs of each retained configuration. Each cutoff uses one recorded utilization profile per run, with the latest record at or before the cutoff; the primary rule uses that profile directly. Appendix~\ref{app:run-contract-new} specifies checkpoint lookup and signal provenance.

\subsection{Reliability and cost}\label{sec:reliability-cost}
A small observation set can miss one of a unit's states and underestimate its variation. With a fixed network map and independent identically distributed inputs, the plug-in estimate $\widetilde U$ is biased downward in expectation, with per-coordinate bias at most $B^{-1/2}$, and its geometric aggregation is also conservative. Both approach their population values as the observation count grows, while the recorded odd-batch multiplier can introduce upward bias (Appendix~\ref{app:estimation-new}, Propositions~\ref{prop:bias-new} and~\ref{prop:gm-bias-new}). These guarantees assume independent observations and a fixed response map. Tokens within one sequence, states along a trajectory and training-mode batch normalization violate them; the recorded value then keeps its empirical meaning without the population guarantee. Because $G$ averages geometrically over the specified modules, the observation count, the axes and the module identities belong to the measurement protocol.

Computing $G$ from the responses of an existing forward pass adds no forward or backward passes. Thresholding a tensor with $B$ observations and $n_\ell$ coordinates costs $O(Bn_\ell)$, reducing its counts costs $O(n_\ell)$, and the geometric aggregation costs $O(L)$. An independent probe of $n_{\rm pr}$ inputs in batches of $B$ adds $\lceil n_{\rm pr}/B\rceil$ forwards: 2,048 inputs in batches of 256 require eight. The \acs{RL} probes are collected once, before training. At the 5\% cutoff, computing utilization took a median $0.31\%$ (90th percentile $1.15\%$) of elapsed training time across the 1,104 runs with timing records; the largest task median is $5.81\%$, for RoBERTa--MNLI. These are timing ratios of the executed protocol rather than a paired comparison with uninstrumented runs. The effective-rank control instead requires a singular-value decomposition of each $B\times n_\ell$ feature matrix.

\section{Experimental design and results}\label{sec:experiments-new}
The experiments answer the third question of the introduction: does adding $G$ help us choose better configurations from an early training prefix? We define the completed-run benchmark and selection regret, then report the controlled mechanism study, the early selection comparisons and the resource-allocation replays. The final checks examine sensitivity across tasks, coefficients and objective definitions. Appendices~\ref{app:reproduction-new} and~\ref{app:results-new} give the protocols and extended results.

\subsection{Benchmark, objectives and resource accounting}\label{sec:evaluation-protocol}
To judge an early choice, we need to know how all candidates would finish. We therefore use completed training runs and replay decisions using only the records available by each early cutoff. For example, a decision at 5\% sees measurements at or before 5\%, while the completed runs reveal which retained configuration ultimately performs best.
The benchmark has 23 experiments and 1,104 completed runs: four \acs{CNN}, four \acs{MLP}, six language, six reinforcement-learning and three vision-transformer experiments. Each experiment has 16 nominal configurations, each run with seeds $\{0,1,2\}$. All $23\times16=368$ nominal configurations enter the strict comparison as complete three-seed groups with consistent architectures and available measurements; this count coincides with, but is unrelated to, the 368 selection decisions defined below ($23\times4\times4$). Every pair of rules is evaluated on the same eligible configurations. Utilization comes from training observations in 19 experiments, including rollout observations in the two \acs{PPO} tasks, and from a fixed probe in the four remaining \acs{RL} tasks (R3--R6). Appendix~\ref{app:architectures-new} gives architectures and budgets; Appendix~\ref{app:grids-new} gives search spaces and eligibility. Appendices~\ref{app:run-contract-new} and~\ref{app:monitoring-new} specify saved records and activation measurements.

We judge a configuration by the mean of its three seeds' best evaluation values within their full training budgets. Classification and language use the lowest recorded evaluation loss; \acs{RL} uses the negative of the highest recorded evaluation return, so that smaller values always mean better results. The best configuration in the complete grid is the \emph{oracle}, the reference an ideal selection would retain. Appendix~\ref{app:seed-targets-new} checks other seed summaries.

Early selection uses a different record: the current evaluation loss at training fractions $\tau\in\{0.05,0.10,0.15,0.20\}$, or the current negated evaluation return in \acs{RL}. \emph{Evaluation} denotes this early signal in the tables. For language tasks, the early signal is the loss on a fixed validation subset, evaluated more often than the full validation set. Four tasks (C3, C4, V1 and V3) use the official test split in this evaluation role; the other 19 use a validation split or separate evaluation episodes. Both selectors read the same early signal and are judged against the same oracle, so this choice applies equally to both rules. Restricting the benchmark to the 19 tasks with their own validation data gives mean regret $4.60\%$ for Evaluation and $3.29\%$ for $G$, with \acs{CVaR}$_{25}$ (the average regret of the worst quarter of decisions, defined below) $17.66\%$ versus $12.79\%$. C1 and C2 evaluate on the official validation sets of ImageNet-100 and Tiny ImageNet, commonly reported as test sets; excluding these two as well gives $4.95\%$ versus $3.52\%$. Appendix~\ref{app:run-contract-new} specifies the early and full-budget fields.

For configurations $i=1,\ldots,N$ and seeds $s=1,\ldots,S$, let $J_{is}$ be the best recorded evaluation objective within the nominal budget, oriented toward minimization. Set $J_i=S^{-1}\sum_sJ_{is}$. Retaining a set $A$ of $K$ configurations and completing them yields $J(A)=\min_{i\in A}J_i$. The full grid supplies $J^\star=\min_iJ_i$ and $J^{\max}=\max_iJ_i$.
\begin{definition}[Selection regret]\label{def:regret}
Native simple regret is $\Reg(A)=J(A)-J^\star$. Range-normalized regret is
\[
R(A)=\frac{J(A)-J^\star}{J^{\max}-J^\star},
\]
with value zero when all objectives coincide. Tables report $100R(A)$, the percentage of the observed candidate-objective range.
\end{definition}
The numerator measures the performance lost by the early choice. Suppose the best and worst full-budget losses are $0.20$ and $0.60$, and the best retained candidate has loss $0.24$. The loss gap is $0.04$, and range-normalized regret is $0.04/0.40=0.10$, reported as $10\%$. It is a percentage of the candidate range. Retaining the oracle gives zero; retaining only the worst gives $100\%$. Positive affine changes of the objective leave the ratio unchanged, which accommodates losses and rewards with different scales and origins. A larger candidate range makes the same native gap smaller on this scale.

For each experiment, we evaluate four training fractions and retain $K\in\{1,3,5,10\}$ configurations. This gives $23\times4\times4=368$ decisions, one per experiment, training fraction and value of $K$, each with equal weight in mean regret. We summarize adverse decisions using \ac{CVaR}: \acs{CVaR}$_{25}$ averages the worst quarter of regrets, \acs{CVaR}$_5$ the worst 5\%, and the maximum records the single largest regret. Precisely, \acs{CVaR}$_q$ averages the largest $\lceil qM/100\rceil$ values among $M$ decisions. A relative reduction compares means as $(\bar R_E-\bar R_G)/\bar R_E$. Reducing regret from $4\%$ to $3\%$ is a one-percentage-point change and a $25\%$ relative reduction in regret; prediction loss itself has a different scale. Because the range depends on the worst, often diverging, candidate, we also normalize by the gap between the median and the best candidate: mean regret then falls from $13.49\%$ to $11.20\%$, and \acs{CVaR}$_{25}$ from $51.91\%$ to $43.18\%$, with the same task-level split of 11 gains, 10 losses and 2 ties.

Measured in full runs, observing $N$ configurations to fraction $\tau$ and completing $K$ costs $N\tau+K(1-\tau)$ per seed; relative to exhaustive training, the nominal cost is $\mathcal C(\tau,K)=\tau+(K/N)(1-\tau)$. With $N=16$, deciding at 10\% and finishing three configurations costs $\mathcal C=0.27$ of exhaustive training, and deciding at 20\% with $K=1$ costs $0.25$. This is nominal training work; measurement and recorded timings are accounted for in Section~\ref{sec:reliability-cost}.

\subsection{Measuring the local functional mechanism}\label{sec:mechanism-new}
Before comparing selectors, we test the theory's local explanation directly, asking whether, at fixed checkpoints, the measured output sensitivities predict the effect of a small bias update on error.
We train small \ac{ReLU} and \ac{GELU} regressors on a fixed nonlinear target. At 144 checkpoints, we measure utilization and the output derivative with respect to each of 16 hidden biases. These derivatives tell us which predictions each bias can change. We also measure how distinct those changes are and how well they match the current errors. On a copy of the checkpoint, we then update only the hidden biases and compare the predicted decrease in centered squared error with the actual decrease. The original training trajectory stays unchanged. Table~\ref{tab:mechanism-new} summarizes the comparison. Appendix~\ref{app:local-protocol-new} gives the protocol; Appendix~\ref{app:local-checks-new} reports the output-derivative and curvature checks and the finite-update comparison.
Median relative prediction errors are $2.22\%$ for \ac{ReLU} and $0.80\%$ for \ac{GELU}; all measured trials reduce the centered objective. The \ac{ReLU} response-variance bound holds in all 992 eligible coordinate checks. All 144 \ac{ReLU} module checks (two hidden layers at each of 72 checkpoints) satisfy the theorem's coordinate-count and curvature certificates using measured output derivatives and conditioning. Scaling only the output weights preserves $G$ while scaling response covariance quadratically. This intervention demonstrates why the theorem keeps utilization and the effect of hidden responses on the output as separate ingredients. These checks confirm the local approximation and the stated bounds where their assumptions can be measured; the attainable improvement also depends on conditioning and residual alignment, as the theorem states.

\begin{table}[!htb]\centering\small
\caption{Controlled local adaptation at 72 checkpoints per activation. Corr. is the Pearson correlation between predicted and realized decrease; median error is their absolute difference relative to predicted decrease. Positive gain counts improving trials. Correlations are rounded to three decimals and other entries to two.}
\label{tab:mechanism-new}
\begin{tabular*}{\linewidth}{@{\extracolsep{\fill}}lcccc@{}}
\toprule
Activation & Checkpoints & Corr. & Median error (\%) & Positive gain \\
\midrule
\acs{GELU} & 72 & 0.998 & 0.80 & 72/72 \\
\acs{ReLU} & 72 & 0.996 & 2.22 & 72/72 \\
\bottomrule
\end{tabular*}

\end{table}

\subsection{Early selection and competitive controls}\label{sec:competitive-new}
To test whether the activation measurement helps choose which runs to finish, we compare Evaluation alone with Evaluation plus $G$ and with several alternative signals. Each combined control uses the same Evaluation term and adds one diagnostic rank, just as our rule does. Standalone learning-curve predictors instead rank their predictions of later performance. $G$ keeps coefficient $1/2$ in every comparison. Each alternative coefficient is chosen to minimize mean regret over the experiments where that signal is available, using the common grid $\lambda\in\{0,1/8,1/4,1/3,1/2,2/3,3/4,1\}$ (Appendix~\ref{app:weights-new}).

The optimization controls measure gradient, parameter and update magnitudes; smaller norms receive better auxiliary ranks. Sparsity measures the recorded fraction of zero or near-zero activation entries and favors smaller values. The effective-rank control measures how broadly a representation uses different singular directions and favors larger values, as does $G$. Curve controls use the best evaluation observed so far or extrapolate its trend using only records at or before the cutoff. A \ac{LC-PFN} (\citealp{adriaensen2023lcpfn}) is a pretrained predictor that forecasts the terminal signal from each run's observed learning curve; the three forecasts are averaged across seeds. Appendix~\ref{app:comparators} specifies these implementations and fallback rules. Appendix~\ref{app:objective-robustness-new}, Table~\ref{tab:objective-robustness-new}, checks other definitions of full-budget success.
\begin{table}[!htb]\centering\small
\caption{Complete-support selection over 368 matched decisions. Regrets are percentages of the candidate-objective range; smaller is better. Auxiliary scores contain Evaluation plus the named diagnostic rank with the displayed coefficient, chosen by mean regret on the common grid. Standalone curve rules have no combination coefficient. Bold values are lowest in each column. Grad norm and update/weight select $\lambda=0$, coincide with Evaluation and are omitted.}
\label{tab:main-new}
\begin{tabular*}{\linewidth}{@{\extracolsep{\fill}}llcccc@{}}
\toprule
Score & $\lambda$ & Mean (\%) & \acs{CVaR}$_{25}$ & \acs{CVaR}$_5$ & Worst (\%) \\
\midrule
Evaluation & -- & 3.91 & 15.09 & 41.89 & \textbf{69.30} \\
Eval. + $G$ & $1/2$ & \textbf{2.84} & \textbf{10.94} & \textbf{31.27} & \textbf{69.30} \\
Eval. + Parameter norm & $1/4$ & 3.69 & 14.25 & 38.79 & \textbf{69.30} \\
Eval. + Update norm & $1/2$ & 3.74 & 14.33 & 42.00 & 89.21 \\
Best prefix & -- & 5.79 & 22.04 & 62.90 & 100.00 \\
Eval. + best-prefix rank & $1/4$ & 3.75 & 14.44 & 39.56 & \textbf{69.30} \\
Linear extrapolation & -- & 8.66 & 32.15 & 86.81 & 100.00 \\
Eval. + extrapolation & $1/3$ & 3.32 & 12.82 & 36.14 & \textbf{69.30} \\
\acs{LC-PFN} & -- & 7.82 & 29.67 & 81.43 & 100.00 \\
\bottomrule
\end{tabular*}

\end{table}

Table~\ref{tab:main-new} shows mean range regret falling from $3.91\%$ to $2.84\%$: a $27.40\%$ relative improvement. \acs{CVaR}$_{25}$ falls from $15.09\%$ to $10.94\%$ ($27.53\%$ relative), and \acs{CVaR}$_5$ from $41.89\%$ to $31.27\%$ ($25.34\%$ relative). Geometric utilization gives the smallest mean and both tail averages among the displayed full-support controls, and shares the smallest maximum. Evaluation plus extrapolation, whose selected coefficient is $1/3$, reaches mean $3.32\%$, \acs{CVaR}$_{25}$ $12.82\%$, \acs{CVaR}$_5$ $36.14\%$, and maximum $69.30\%$. The primary correction changes 180 retained sets; regret improves in 33 cells, worsens in 24, and ties in 311. Changed sets can retain the same best candidate, especially at larger $K$; outcome magnitudes determine the average. Combining Evaluation with the \acs{LC-PFN} rank, with its coefficient optimized on the same grid ($\lambda=1/4$), gives mean $3.72\%$, \acs{CVaR}$_{25}$ $14.35\%$ and \acs{CVaR}$_5$ $39.78\%$.

Both primary and reference selectors have largest regret $69.30\%$, attained on CIFAR-10 with the \acs{MLP} at 5\% and $K=1$. The structural correction improves average and tail outcomes while matching the reference's maximum. Agreement of the entire candidate ordering with the final objective is a different question: averaged over experiment--prefix pairs, Evaluation has Spearman and Kendall correlations $0.70$ and $0.56$, versus $0.67$ and $0.52$ with $G$. Regret depends only on the best retained configuration, so $G$ improves consequential selections while Evaluation keeps stronger full-ranking correlation.

Because the grids vary only \acs{LR} and \acs{WD}, $G$ could act as a learning-rate prior. Within each experiment and prefix, the Spearman correlation between $G$ and $\log$ \acs{LR} has median absolute value $0.78$, but its sign varies: averaged over prefixes it is negative in 16 experiments and positive in 7. Its correlation with $\log$ \acs{WD} is weak, with median absolute value $0.07$ on the 17 tasks that vary it. An explicit prior, Evaluation plus the rank of $\log$ \acs{LR} in either orientation with its coefficient optimized on the common grid, reaches at best $3.74\%$ (favoring smaller rates, $\lambda=1/4$); choosing that coefficient on the other tasks gives $4.65\%$, above Evaluation. Adding the half-weight $G$ rank to the optimized prior lowers its mean to $2.93\%$. $G$ is thus strongly tied to the learning rate but does not reduce to a fixed preference over rates. Among aggregates of the same module profiles (Appendix~\ref{app:aggregation-new}, Table~\ref{tab:utilization-new}), the balance term $\log(\mathrm{AM}/\mathrm{GM})$ alone reaches $2.91\%$ and the arithmetic mean $3.37\%$: most of the selection value comes from how evenly utilization is distributed across modules, which is the property the geometric aggregation is designed to capture (Section~\ref{sec:theory-new}).

\begin{figure}[!htb]\centering
\begingroup
\definecolor{figureblue}{RGB}{32,79,110}
\definecolor{figuregray}{RGB}{93,99,104}
\definecolor{figurewarm}{RGB}{164,86,64}
\begin{tikzpicture}
\begin{axis}[scale only axis,width=.58\linewidth,height=.30\linewidth,font=\small,
  tick label style={font=\footnotesize},axis line style={black!45},tick style={black!45},
  xmin=-1.2,xmax=9,ymin=0.45,ymax=5.55,y dir=reverse,
  ytick={1,2,3,4,5},yticklabels={CNN,MLP,NLP,RL,ViT},
  ytick style={draw=none},axis x line*=bottom,axis y line*=left,y axis line style={draw=none},
  yticklabel style={font=\small},xtick={-1,0,2,4,6,8},
  xlabel={Per-task gain, Evaluation minus $G$ (percentage points)},
  xlabel style={font=\small},clip=false,every axis plot/.append style={only marks}]
\fill[black!4] (axis cs:-1.2,1.5) rectangle ([xshift=2.6cm]axis cs:9,2.5);
\fill[black!4] (axis cs:-1.2,3.5) rectangle ([xshift=2.6cm]axis cs:9,4.5);
\draw[black!35] (axis cs:0,0.45)--(axis cs:0,5.55);
\addplot[mark=*,mark size=2pt,figureblue,fill opacity=.85,draw opacity=0] coordinates {
(0.352,0.85)(0.197,1.0)(-0.024,1.15)(-0.200,0.95)
(0.000,1.85)(8.367,2.0)(-0.002,2.15)(-0.798,2.0)
(2.089,3.0)(-0.380,2.85)(0.285,3.1)(-0.008,3.15)(-0.426,3.05)(8.005,3.0)
(1.028,4.0)(0.000,3.85)(-0.307,4.15)(4.562,3.95)(1.887,4.05)(0.016,4.0)
(-0.069,5.0)(0.059,4.85)(-0.002,5.15)};
\addplot[mark=|,mark size=7pt,line width=1.5pt,figurewarm] coordinates {(0.08,1)(1.89,2)(1.59,3)(1.20,4)(-0.004,5)};
\node[font=\footnotesize,anchor=east,figuregray] at (axis cs:8.1,2) {CIFAR-10 MLP};
\node[font=\footnotesize,anchor=east,figuregray] at (axis cs:7.75,3) {T5};
\foreach \y/\a/\b in {1/1.08/1.00,2/10.94/9.05,3/3.42/1.82,4/3.30/2.10,5/0.50/0.51}{
  \edef\tmp{\noexpand\node[font=\noexpand\small,anchor=east] at ([xshift=2.55cm]axis cs:9,\y) {$\a\;\noexpand\to\;\b$};}\tmp}
\node[font=\footnotesize,anchor=south east,figuregray] at ([xshift=2.55cm]axis cs:9,0.45) {mean regret (\%):\quad Evaluation $\to$ $G$};
\node[font=\footnotesize,anchor=south west] at (axis cs:-1.2,0.45) {\tikz\fill[figureblue] (0,0) circle (2pt); task\quad \tikz\draw[figurewarm,line width=1.5pt] (0,-3.5pt)--(0,3.5pt); family mean};
\end{axis}
\end{tikzpicture}
\endgroup
\caption{Per-task gain, Evaluation minus $G$, in mean range regret over the 16 primary cells (percentage points; positive values favor $G$). The right column gives family mean regret.}
\label{fig:families-new}
\end{figure}
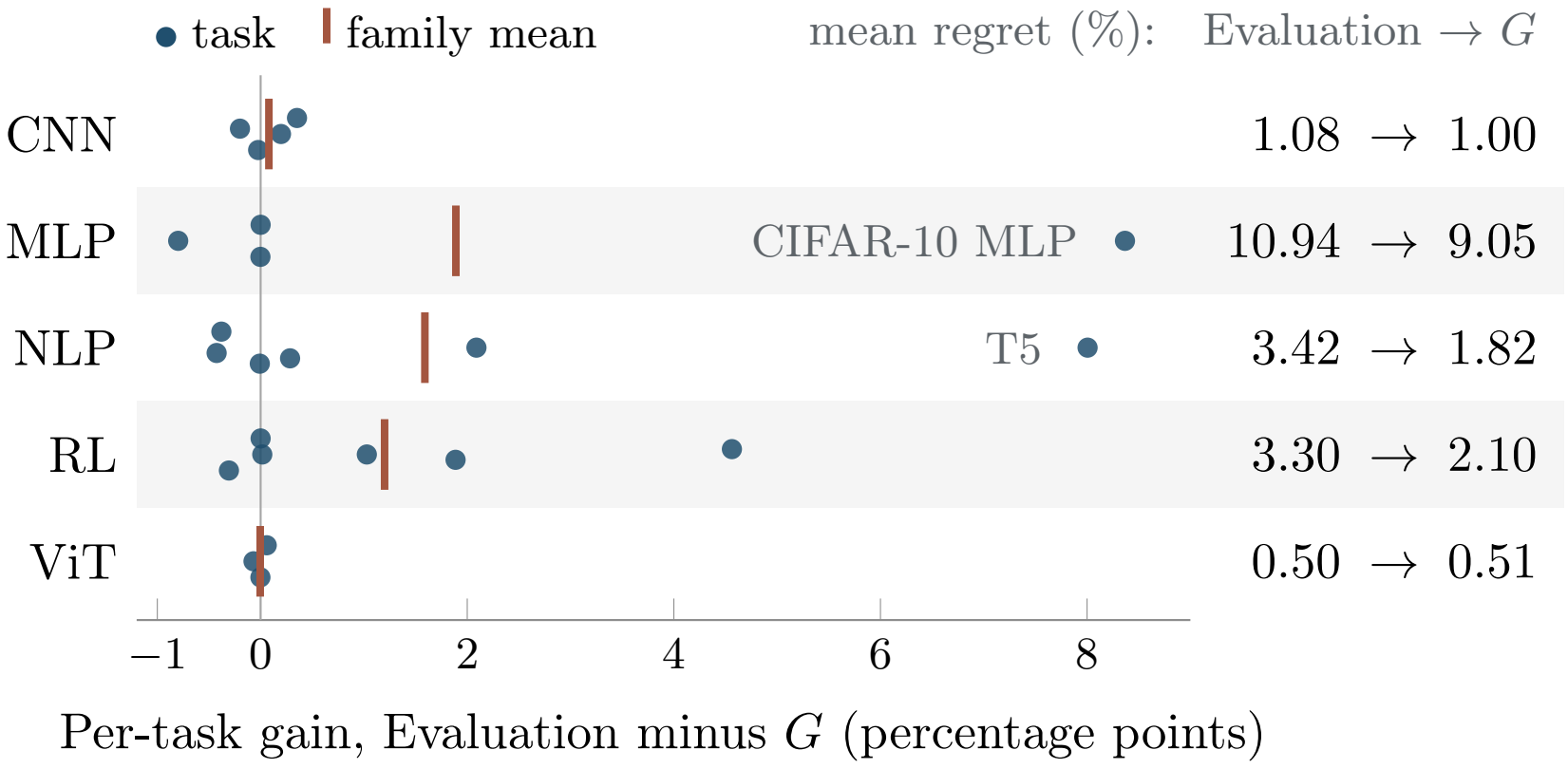
Appendix~\ref{app:experiment-results-new}, Table~\ref{tab:all-experiments-new}, resolves individual tasks. Figure~\ref{fig:families-new} shows gains over Evaluation in \acs{CNN}, \acs{MLP}, language, and reinforcement-learning family means. The gain is concentrated: the CIFAR-10 \acs{MLP} and T5 contribute 66\% of the summed per-task gain; over the other 21 tasks the mean gain is $0.39$ percentage points, with nine gains, ten losses and two ties. Vision transformers are nearly tied, with a difference below $0.01$ percentage points favoring Evaluation. \acs{CNN} and vision-transformer Evaluation already have low mean regret, leaving relatively little absolute room for improvement. A targeted offline check removes the two recorded \acs{CNN} global-pooling hooks: \acs{CNN} mean regret rises from $1.00\%$ to $1.65\%$ (Appendix~\ref{app:acquisition-partition-new}, Table~\ref{tab:cnn-hooks-new}). The monitored modules, including these pooling outputs, were fixed in the training code before any run was executed; the check shows that the measurement depends on them.

\begin{figure}[!htb]\centering
\begingroup
\definecolor{figureblue}{RGB}{32,79,110}
\definecolor{figuregray}{RGB}{93,99,104}
\definecolor{figurewarm}{RGB}{164,86,64}
\begin{tikzpicture}
\pgfplotsset{journal axis/.style={font=\small,tick label style={font=\footnotesize},
  label style={font=\small},title style={font=\small},
  axis line style={black!45},tick style={black!45},
  grid style={black!10},scaled ticks=false,
  ticklabel style={/pgf/number format/fixed,/pgf/number format/precision=2}}}
\begin{axis}[journal axis,width=.72\linewidth,height=.34\linewidth,
  axis lines=left,
  axis line style={draw=none},tick style={draw=none},clip=false,
  xmin=-.5,xmax=3.5,ymin=-.5,ymax=3.5,y dir=reverse,
  xtick={0,1,2,3},xticklabels={1,3,5,10},
  ytick={0,1,2,3},yticklabels={5\%,10\%,15\%,20\%},
  xlabel={Retained configurations $K$},
  ylabel={Training prefix $\tau$}]
\path[fill=figureblue!69.972284,draw=white,line width=1pt] (axis cs:-0.5,-0.5) rectangle (axis cs:0.5,0.5);
\node[font=\footnotesize,text=white] at (axis cs:0,0) {+3.61};
\path[fill=figureblue!44.342757,draw=white,line width=1pt] (axis cs:0.5,-0.5) rectangle (axis cs:1.5,0.5);
\node[font=\footnotesize,text=black!85] at (axis cs:1,0) {+2.14};
\path[fill=figureblue!7.034462,draw=white,line width=1pt] (axis cs:1.5,-0.5) rectangle (axis cs:2.5,0.5);
\node[font=\footnotesize,text=black!85] at (axis cs:2,0) {0.00};
\path[fill=figurewarm!7.024957,draw=white,line width=1pt] (axis cs:2.5,-0.5) rectangle (axis cs:3.5,0.5);
\node[font=\footnotesize,text=black!85] at (axis cs:3,0) {0.00};
\path[fill=figurewarm!22.534338,draw=white,line width=1pt] (axis cs:-0.5,0.5) rectangle (axis cs:0.5,1.5);
\node[font=\footnotesize,text=black!85] at (axis cs:0,1) {-0.89};
\path[fill=figureblue!63.257789,draw=white,line width=1pt] (axis cs:0.5,0.5) rectangle (axis cs:1.5,1.5);
\node[font=\footnotesize,text=white] at (axis cs:1,1) {+3.22};
\path[fill=figureblue!14.129939,draw=white,line width=1pt] (axis cs:1.5,0.5) rectangle (axis cs:2.5,1.5);
\node[font=\footnotesize,text=black!85] at (axis cs:2,1) {+0.41};
\path[fill=figureblue!7.000000,draw=white,line width=1pt] (axis cs:2.5,0.5) rectangle (axis cs:3.5,1.5);
\node[font=\footnotesize,text=black!85] at (axis cs:3,1) {0.00};
\path[fill=figureblue!82.000000,draw=white,line width=1pt] (axis cs:-0.5,1.5) rectangle (axis cs:0.5,2.5);
\node[font=\footnotesize,text=white] at (axis cs:0,2) {+4.29};
\path[fill=figurewarm!8.784650,draw=white,line width=1pt] (axis cs:0.5,1.5) rectangle (axis cs:1.5,2.5);
\node[font=\footnotesize,text=black!85] at (axis cs:1,2) {-0.10};
\path[fill=figurewarm!8.129886,draw=white,line width=1pt] (axis cs:1.5,1.5) rectangle (axis cs:2.5,2.5);
\node[font=\footnotesize,text=black!85] at (axis cs:2,2) {-0.06};
\path[fill=figureblue!7.499172,draw=white,line width=1pt] (axis cs:2.5,1.5) rectangle (axis cs:3.5,2.5);
\node[font=\footnotesize,text=black!85] at (axis cs:3,2) {+0.03};
\path[fill=figureblue!80.036070,draw=white,line width=1pt] (axis cs:-0.5,2.5) rectangle (axis cs:0.5,3.5);
\node[font=\footnotesize,text=white] at (axis cs:0,3) {+4.18};
\path[fill=figureblue!12.244705,draw=white,line width=1pt] (axis cs:0.5,2.5) rectangle (axis cs:1.5,3.5);
\node[font=\footnotesize,text=black!85] at (axis cs:1,3) {+0.30};
\path[fill=figureblue!7.256175,draw=white,line width=1pt] (axis cs:1.5,2.5) rectangle (axis cs:2.5,3.5);
\node[font=\footnotesize,text=black!85] at (axis cs:2,3) {+0.01};
\path[fill=figureblue!7.000000,draw=white,line width=1pt] (axis cs:2.5,2.5) rectangle (axis cs:3.5,3.5);
\node[font=\footnotesize,text=black!85] at (axis cs:3,3) {0.00};
\end{axis}
\end{tikzpicture}
\endgroup

\caption{Mean regret difference, Evaluation minus $G$, at each primary prefix and continuation count. Positive values favor $G$. Values are percentage points of candidate-range regret. Differences are computed before rounding.}\label{fig:regimes-new}\end{figure}
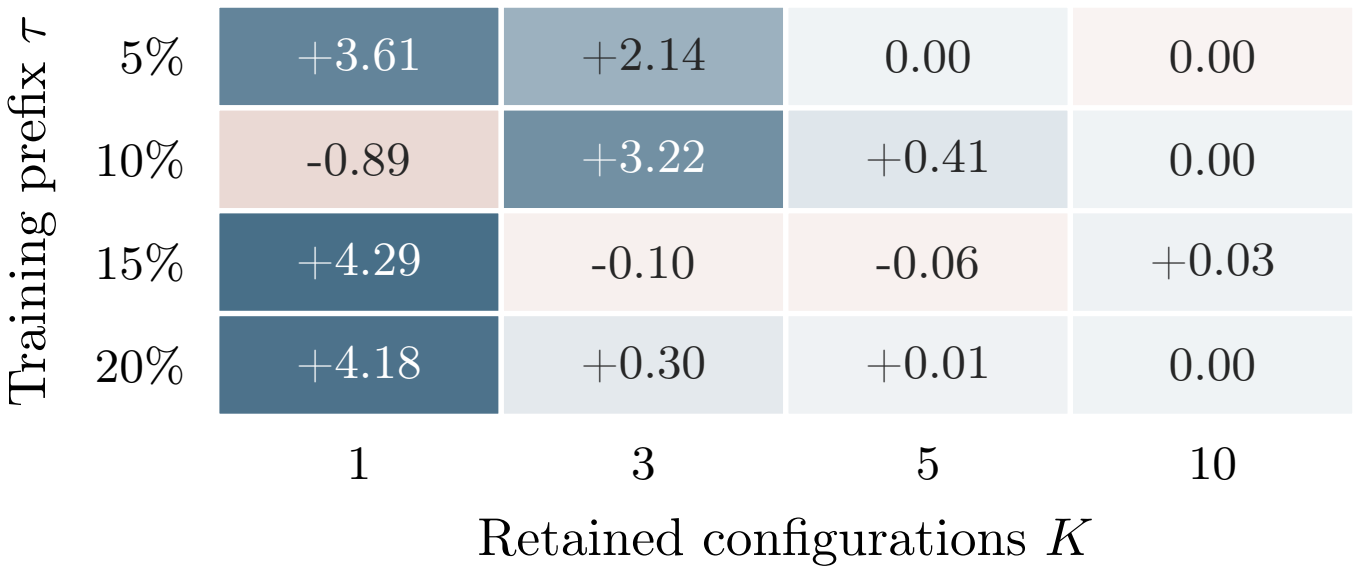

Figure~\ref{fig:regimes-new} resolves when the correction is useful. At $K=1$, mean regret falls from $9.19\%$ to $6.39\%$; at $K=3$, from $4.63\%$ to $3.24\%$. Averaging over $K$, each primary prefix favors $G$; at 20\%, means are $2.91\%$ and $1.78\%$. At $K=10$, both are near the oracle, with means $0.53\%$ and $0.52\%$; with $N=16$, retaining ten candidates is rarely discriminative. Appendix~\ref{app:prefix-new}, Tables~\ref{tab:tau-k-new} and~\ref{tab:temporal-new}, provides every primary cell and additional training prefixes.

For partial-coverage diagnostics, Table~\ref{tab:matched-new} recomputes every policy on identical eligible configurations, seeds and decision cells. Sparsity and training loss share the 17 non-\acs{RL} tasks; effective rank has 11-task support. These are evaluation-plus-diagnostic controls, including the $G$ rows.
The effective-rank control adapts RankMe (\citealp{garrido2023rankme}) as a centered variant combined with Evaluation; Appendix~\ref{app:comparators} specifies it.
\begin{table}[!htb]\centering\small
\caption{Matched-support evaluation-plus-diagnostic controls. Every auxiliary score includes Evaluation. Regrets are range percentages; bold identifies the best value within each common-support block.}\label{tab:matched-new}
\begin{tabular*}{\linewidth}{@{\extracolsep{\fill}}lclcccc@{}}
\toprule
Subset & Tasks & Decision score & Mean & \acs{CVaR}$_{25}$ & \acs{CVaR}$_5$ & Worst \\
\midrule
Non-\acs{RL} & 17 & Evaluation & 4.12 & 15.76 & 47.39 & \textbf{69.30} \\
Non-\acs{RL} & 17 & Eval. + $G$ 1/2 & \textbf{3.10} & \textbf{11.80} & \textbf{34.89} & \textbf{69.30} \\
Non-\acs{RL} & 17 & Eval. + Sparsity 3/4 & 3.68 & 13.89 & 41.29 & \textbf{69.30} \\
Non-\acs{RL} & 17 & Eval. + Train loss 1/3 & 3.81 & 14.62 & 44.34 & \textbf{69.30} \\
\addlinespace[3pt]\midrule\addlinespace[3pt]
Eff. rank & 11 & Evaluation & 4.51 & 17.53 & 53.27 & \textbf{69.30} \\
Eff. rank & 11 & Eval. + $G$ 1/2 & \textbf{3.79} & \textbf{14.67} & \textbf{44.53} & \textbf{69.30} \\
Eff. rank & 11 & Eval. + Eff. rank 0$^{*}$ & 4.51 & 17.53 & 53.27 & \textbf{69.30} \\
\bottomrule
\end{tabular*}

\par\smallskip\begin{minipage}{\linewidth}\footnotesize
$^{*}$Writing $R_{\rm rep}$ for effective representation rank, the score is $\pi(e)+\lambda\pi(-R_{\rm rep})$: smaller ranks of $-R_{\rm rep}$ favor larger representation rank, following RankMe's selection orientation. The optimum over the common grid is zero, recovering Evaluation. Appendix~\ref{app:transfer}, Table~\ref{tab:transfer-new}, gives held-out coefficient selection.
\end{minipage}\end{table}

The optimized sparsity coefficient is $3/4$, giving mean $3.68\%$ versus $3.10\%$ for $G$ on the 17-task support. Training loss selects $1/3$ and gives $3.81\%$ there. Effective rank selects zero, giving $4.51\%$ versus $3.79\%$ for $G$ on its 11 tasks. The different $G$ means reflect different task collections, with Evaluation information held fixed within each comparison.

\subsection{Structural information in resource allocation}\label{sec:allocation-results}
The one-shot comparison makes one early choice. Resource-allocation methods instead discard and continue candidates at several checkpoints. At each such decision, called a promotion, we apply Eq.~\eqref{eq:primary-new} and recompute the ranks among the candidates with available measurements. \acs{ASHA} promotes individual runs using their own signals; the Hyperband and \acs{BOHB}-style replays promote three-seed configurations. Each pair starts from the same candidate streams and allocation schedule and differs only in the score used at every promotion. In the \acs{BOHB}-style pair, both scores receive the same proposed configurations from the finite grid; in \acs{ASHA}, recorded durations and simulated worker availability determine when a run reaches each promotion checkpoint. Appendix~\ref{app:replays-new} specifies the simulated events and budgets.
\begin{table}[!htb]\centering\small
\caption{Paired offline promotion replays on 23 experiments. \acs{ASHA} promotes individual runs; Hyperband and \acs{BOHB}-style replays promote three-seed configurations. Repetitions are averaged within tasks before computing mean, \acs{CVaR}$_{25}$, \acs{CVaR}$_5$, and maximum. $G$ uses coefficient $1/2$ at every promotion. Regret and nominal cost are percentages. The \acs{BOHB}-style block also reports Evaluation plus half-weight extrapolation, with its coefficient fixed at $1/2$ as for $G$. Bold values win within each block.}
\label{tab:schedulers-new}
\begin{tabular*}{\linewidth}{@{\extracolsep{\fill}}llccccc@{}}
\toprule
Replay & Score & Mean & \acs{CVaR}$_{25}$ & \acs{CVaR}$_5$ & Worst & Cost \\
\midrule
Hyperband & Evaluation & \textbf{2.11} & \textbf{5.70} & \textbf{11.77} & \textbf{11.94} & \textbf{46.25} \\
Hyperband & $G$ & 2.25 & 5.94 & 12.06 & 12.19 & \textbf{46.25} \\
\addlinespace[4pt]\midrule\addlinespace[4pt]
\acs{BOHB}-style & Evaluation & 2.65 & 7.51 & 11.88 & 13.60 & \textbf{46.25} \\
\acs{BOHB}-style & $G$ & \textbf{2.20} & \textbf{5.84} & 9.92 & 10.32 & \textbf{46.25} \\
\acs{BOHB}-style & Eval. + extrapolation & 2.31 & 6.14 & \textbf{9.82} & \textbf{10.16} & \textbf{46.25} \\
\addlinespace[4pt]\midrule\addlinespace[4pt]
\acs{ASHA} (4) & Evaluation & \textbf{3.97} & 12.07 & \textbf{22.42} & \textbf{27.26} & 21.76 \\
\acs{ASHA} (4) & $G$ & 3.99 & \textbf{12.00} & 23.05 & 33.62 & \textbf{21.50} \\
\addlinespace[4pt]\midrule\addlinespace[4pt]
\acs{ASHA} (8) & Evaluation & \textbf{3.88} & \textbf{11.82} & \textbf{22.15} & \textbf{27.05} & 21.47 \\
\acs{ASHA} (8) & $G$ & 3.94 & 11.86 & 22.55 & 33.30 & \textbf{21.21} \\
\addlinespace[4pt]\midrule\addlinespace[4pt]
\acs{ASHA} (12) & Evaluation & 4.03 & 12.35 & 25.13 & \textbf{31.60} & 21.32 \\
\acs{ASHA} (12) & $G$ & \textbf{3.91} & \textbf{11.63} & \textbf{23.05} & 35.22 & \textbf{21.06} \\
\bottomrule
\end{tabular*}

\end{table}
Hyperband uses 200 paired streams. \acs{ASHA} uses 100 paired arrivals and 4, 8, or 12 virtual workers with recorded incremental durations. Appendix~\ref{app:replays-new} gives brackets, fidelity mapping, ties, and event rules.

Table~\ref{tab:schedulers-new} shows that $G$ improves mean regret and both tail averages in \acs{BOHB}-style replay and in \acs{ASHA} with 12 workers; with 4 and 8 workers the two selectors are within $0.06$ percentage points in mean regret, slightly favoring Evaluation. Its \acs{BOHB}-style mean is $2.20\%$ versus $2.65\%$ for Evaluation, with a smaller maximum as well. Its \acs{ASHA} means are $3.99\%$, $3.94\%$ and $3.91\%$, versus $3.97\%$, $3.88\%$ and $4.03\%$ at 4, 8 and 12 workers. \acs{ASHA}'s maximum is larger under $G$, distinguishing average and tail gains from the most adverse task. In Hyperband, $G$ has mean $2.25\%$ versus $2.11\%$ for Evaluation; Evaluation also has smaller tail averages. Because repetitions are averaged within tasks, these tail summaries rest on only six and two task means.

We also compare $G$ with a learning-curve correction in the \acs{BOHB}-style replay. With the same fixed proposals, $G$ reaches mean regret $2.20\%$, versus $2.31\%$ for Evaluation plus half-weight extrapolation. These comparisons change which candidates are promoted, while keeping proposal streams fixed. \acs{ASHA} additionally depends on arrival order, which the replay determines from recorded durations and simulated worker availability.

\subsection{Uncertainty, sensitivity and transfer}\label{sec:robustness}
The final question is whether the average gain depends too strongly on particular tasks or choices in the analysis. We examine task-level uncertainty, changes in the weight given to $G$ and alternative definitions of eventual success. We also ask whether choosing a coefficient on other tasks transfers to the task being evaluated. That procedure is assessed separately from the fixed half-weight rule.
To measure how sensitive the observed gain is to the particular mix of tasks, we treat experiment identifiers as the statistical units, preserving all sixteen prefix--$K$ cells together. The paired cluster bootstrap uses 50,000 draws (seed 20260926). Mean gain is $1.07$ percentage points. The 95\% percentile intervals are $[0.18,2.18]$ percentage points and $[6.55,47.96]\%$ relative gain. Each relative bootstrap draw recomputes both selectors' means and the Evaluation denominator on the same sampled tasks. At the level of individual tasks the evidence is weaker: $G$ lowers mean regret in 11 experiments, raises it in 10 (three of them by less than $0.01$ percentage points) and ties in 2. A sign test therefore gives $p=1.00$, the Wilcoxon signed-rank test $p=0.22$, and the paired sign-flip test on mean gains $p=0.04$: the average gain comes from a few tasks with large improvements rather than from consistent gains across tasks. Removing any single experiment leaves a positive mean gain: $0.74$--$1.16$ percentage points, or $20.50$--$35.88\%$ relative to that reduced set's Evaluation mean.

These resampling summaries describe variation within the observed task collection, given its scope, metric and coefficient. Because the coefficient and the benchmark scope were fixed on this same collection, they do not by themselves estimate performance on new tasks. Held-out coefficient selection provides that estimate (Appendix~\ref{app:transfer}, Table~\ref{tab:transfer-new}). Choosing the coefficient on the other 22 tasks and applying it to each held-out task gives mean regret $3.42\%$ versus $3.91\%$ for Evaluation, and \acs{CVaR}$_{25}$ $13.15\%$ versus $15.09\%$. Under the same transfer, Evaluation plus extrapolation reaches $3.45\%$, while $G$ keeps the lower \acs{CVaR}$_{25}$ ($13.15\%$ versus $13.23\%$). Holding out whole families gives mean regret $3.41\%$ versus $3.91\%$ for Evaluation, but a larger worst case, $89.21\%$ versus $69.30\%$. Appendix~\ref{app:uncertainty-new}, Table~\ref{tab:uncertainty-new}, reports percentile, BCa and Student intervals at 95\% confidence, alongside paired sign-flip, signed-rank and influence summaries.

The coefficient sweep in Appendix~\ref{app:weights-new} (Table~\ref{tab:weights-new}) attains its smallest mean at $1/2$, the coefficient adopted uniformly across one-shot and promotion comparisons. This is an exploratory choice on the observed benchmark. The rank-combination controls use the same coefficient grid. Appendix~\ref{app:epsilon-new}, Table~\ref{tab:epsilon-new}, evaluates numerical stability with the same fixed primary coefficient.

Objective robustness in Appendix~\ref{app:objective-robustness-new}, Table~\ref{tab:objective-robustness-new}, preserves the early decisions while replacing the terminal oracle. Mean regret falls from $7.14\%$ to $5.94\%$ using the last checkpoint within budget and, to rounding, using the final checkpoint, which differs only for runs recorded beyond their budget. The grid-based global-incumbent variant also favors $G$. The advantage thus holds across these temporal objectives.

Appendix~\ref{app:release-new} explains how the release rebuilds and checks these results. The experiments separate the two questions posed at the start: the small-network study checks the local meaning of activation variation, and the completed-run comparisons measure whether using it improves early choices.

\section{Discussion and conclusions}
Choosing runs early usually means judging their current evaluation results before training has finished. This work adds a view of what happens inside the network: how often its monitored responses use different activation states for different inputs. $G$ combines those observations in a way that rewards utilization across modules and gives low-utilization modules greater influence. Its mathematical interpretation starts with a concrete question: how many activation states would be described incorrectly if every unit were assigned one fixed state? The functional analysis then shows when this variation can support useful output corrections, when state changes affect the output, provide distinct responses and align with the remaining error. The controlled study measures these ingredients and compares predicted with actual corrections.

The resulting half-weight rank rule reduces mean selection regret by $27.40\%$ on the 23-experiment benchmark. Average regret in the worst quarter and worst 5\% of decisions falls by $27.53\%$ and $25.34\%$, with equal maximum regret. Four family means favor $G$ and vision transformers are nearly tied. Comparisons use the same eligible candidates and include optimized diagnostic controls and learning-curve predictors. When decisions recur, adding $G$ improves mean and both tail averages in \acs{BOHB}-style promotion and in \acs{ASHA} with 12 workers. With 4 and 8 workers the two \acs{ASHA} selectors are practically tied, Hyperband favors Evaluation, and \acs{ASHA}'s maximum is larger with $G$. The signal's value thus depends on how and when candidates are selected, as the paired experiments make explicit.

The largest gains occur early, when current prediction quality and internal state variation can supply complementary information. Later in training, evaluation provides more direct evidence of the outcome being selected: from 30\% of training onward, Evaluation alone has lower mean regret than the combined score (Appendix~\ref{app:prefix-new}, Table~\ref{tab:temporal-new}). In practice, we recommend using $G$ for continuation decisions taken within roughly the first 20\% of training. The theory offers an interpretation of differences across tasks: the same utilization can reach the output differently or match the remaining errors differently. Measuring how these responses affect the output and align with the remaining error in larger architectures would test this hypothesis. Coefficient sensitivity, transfer from other tasks, alternative objectives and task-level uncertainty already examine the stability of the observed selection gains.

\paragraph{Limitations}
The benchmark varies only the learning rate and weight decay, over 16 configurations with three seeds per task; $G$ is strongly correlated with the learning rate, although an explicit learning-rate prior does not reproduce its gain, and larger or conditional search spaces remain untested. The coefficient and the benchmark scope were fixed on the same tasks, and held-out coefficient selection gives a smaller gain, $3.42\%$ versus $3.91\%$, and a larger worst case. Four tasks use the official test split, and two more the official validation sets commonly reported as test sets, as their early evaluation signal; restricting the benchmark to the remaining tasks preserves the gain. The gain is concentrated: two tasks account for $66\%$ of it, and per-task tests do not show a consistent improvement. In resource allocation, $G$ does not help Hyperband or \acs{ASHA} with 4 and 8 workers, and increases the worst case of \acs{ASHA}. The conditions of Theorem~\ref{thm:adaptation-new} can be verified only in the small controlled networks, so in the benchmark the theory serves as an interpretation of $G$ rather than as an explanation of the observed gains. Finally, the measurement depends on which tensors are monitored, and these hooks are architecture-specific.

Together, the results provide an interpretable activation measurement, a simple rule for using it and a reproducible account of where it improves early training decisions.

\FloatBarrier

\section*{CRediT authorship contribution statement}
\textbf{Alberto Fern\'andez-Hern\'andez:} Conceptualization, Methodology, Formal analysis, Investigation, Software, Data curation, Validation, Visualization, Writing -- original draft, Writing -- review \& editing. \textbf{Jose I. Mestre, Cristian P\'erez-Corral, Manuel F. Dolz, and Enrique S. Quintana-Ort\'i:} Conceptualization, Writing -- review \& editing. All authors reviewed and approved the final manuscript.

\section*{Declaration of competing interest}
The authors declare that they have no known competing financial interests or personal relationships that could have appeared to influence the work reported in this paper.

\section*{Data availability}
The benchmark inputs, run inventory, resolved training configurations, analysis programs and reproduction instructions accompany the article's code release at \url{https://github.com/AlbertoFdezHdez/ActivationStatesForHyperparameterSelection}, archived on Zenodo as version v1.2.1 (\citealp{fernandez2026release}). Appendix~\ref{app:reproduction-new} specifies the training, measurement and replay protocols. The release links those protocols to executable analyses, input hashes and expected numerical outputs.

\section*{Declaration of generative AI and AI-assisted technologies in the manuscript preparation process}
During the preparation of this work, the authors used OpenAI Codex and Anthropic Claude to assist with manuscript drafting and revision, mathematical exposition, and document preparation. After using these tools, the authors critically reviewed and verified the material, edited and rewrote it as appropriate, and approved the final manuscript. The authors take full responsibility for the accuracy, integrity, and content of the published article.

\section*{Acknowledgements}
This research was funded by the projects PID2023-146569NB-C21 and PID2023-146569NB-C22 supported by MICIU/AEI/\allowbreak10.13039/\allowbreak501100011033 and ERDF/UE. Alberto Fern\'andez-Hern\'andez was supported by the predoctoral grant PREP2023-001826 supported by MICIU/AEI/\allowbreak10.13039/\allowbreak501100011033 and ESF+. Jose I. Mestre was supported by the predoctoral grant ACIF/2021/281 of the \emph{Generalitat Valenciana}. Cristian P\'erez-Corral received support from the \emph{Conselleria de Educaci\'on, Cultura, Universidades y Empleo} (reference CIACIF/2024/412) through the European Social Fund Plus 2021--2027 (FSE+) program of the \emph{Comunitat Valenciana}. Manuel F. Dolz was supported by grant CNS2025-165098 funded by MICIU/AEI/\allowbreak10.13039/\allowbreak501100011033 and by the Plan Gen--T grant CIDEXG/2022/013 of the \emph{Generalitat Valenciana}.

The authors conducted the study design, data collection, analysis, interpretation, manuscript preparation and submission independently of the funding bodies.

\bibliographystyle{elsarticle-harv}
\renewcommand{\bibfont}{\small}
\bibliography{references}
\par\medskip
\edef\lastmainequation{\arabic{equation}}
\appendix
\counterwithout*{equation}{section}
\setcounter{equation}{\lastmainequation}
\renewcommand{\thesection}{\Alph{section}}
\renewcommand{\theequation}{\arabic{equation}}
\renewcommand{\thetable}{\arabic{table}}
\renewcommand{\thefigure}{\arabic{figure}}
\noindent\textbf{Guide to the appendices.} For the proofs and the conditions linking activation states to output adjustments, see Appendix~\ref{app:theory-new}. For how to collect activations, estimate $G$ and account for its cost, see Appendix~\ref{app:measurement}. Appendix~\ref{app:reproduction-new} gives the training and offline comparison protocols, and Appendix~\ref{app:local-study-new} explains the small-network tests of the theory. Appendix~\ref{app:results-new} provides the task-by-task results and sensitivity checks behind the main comparisons.

\section{Mathematical foundations and functional guarantees}\label{app:theory-new}
This appendix supplies the proofs behind Section~\ref{sec:theory-new}. The first two subsections explain what $U$ and $G$ measure. The next two prove the output-response results and extend them to smooth activations. Each proof starts from the main-text definitions and states the conditions it needs.

\subsection{Module utilization and state variation}\label{app:state-variation}
For each coordinate, replace all its observed states with either zero or one. Choosing its more frequent state minimizes the mismatch. We first prove that this error is $U/2$, then connect $U$ to binary variance and to disagreement between two inputs.
\begin{proof}[Proof of Lemma~\ref{prop:variation-new}]
Assigning zero to coordinate $j$ is wrong exactly when its actual state is one, with probability $p_{\ell j}$. Assigning one is wrong with probability $1-p_{\ell j}$. The better choice has error $\min(p_{\ell j},1-p_{\ell j})=u_{\ell j}/2$. Since each coordinate can be assigned separately, averaging proves $\xi_\ell=U_\ell/2$. For its binary variance, substituting $u_{\ell j}=2\min(p_{\ell j},1-p_{\ell j})$ gives $p_{\ell j}(1-p_{\ell j})=u_{\ell j}(2-u_{\ell j})/4$. Since $0\le u\le1$, we have $u^2\le u$, hence $u(2-u)\ge u$. Averaging gives $V_\ell\ge U_\ell/4$. Concavity of $u(2-u)$ gives $V_\ell\le U_\ell(2-U_\ell)/4\le U_\ell/2$. For two independent inputs, disagreement occurs when the first state is one and the second zero, or conversely. Thus
$\Prob(g_{\ell j}(X)\ne g_{\ell j}(X'))=2p_{\ell j}(1-p_{\ell j})$.
\end{proof}

\subsection{Geometric aggregation and distributed utilization}\label{app:distributed-new}
The derivative of the geometric mean explains why it emphasizes low-utilization modules: it shows how much $G$ changes when one module's $U$ changes. We then ask what a large $G$ implies about the fraction of modules that can still have very small $U$:
\[
\frac{\partial G}{\partial U_\ell}=\frac{G(U)}{L(U_\ell+\eps)},\qquad
G(U)\le\bar U+\eps,\quad \bar U=L^{-1}\sum_\ell U_\ell.
\]
Differentiation proves the first formula; concavity of $\log$ proves the second, with equality at equal utilizations. The same concavity shows that averaging two unequal utilizations, holding the others fixed, increases $G$. Equal weighting is over monitored modules, whose identities form part of the protocol. Appendix~\ref{app:aggregation-new} compares arithmetic and geometric aggregation on the same observed profiles.
For $G\simeq0.8$, the bound below allows at most about $9.7\%$ of modules to have $U_\ell\le0.1$. The floor also depends on $L$.

The logarithmic aggregate limits how much of the monitored network can have very low utilization. The following finite-dimensional bounds complement the average-variation interpretation in the main text.
\begin{proposition}[Distributed utilization]\label{prop:floor-new}
For $a\in[0,1)$, set $f_a=L^{-1}|\{\ell:U_\ell\le a\}|$. Then
\[
U_\ell\ge\left[\frac{G(U)^L}{(1+\eps)^{L-1}}-\eps\right]_+,\qquad
f_a\le\min\left\{1,\frac{\log[(1+\eps)/G(U)]}
{\log[(1+\eps)/(a+\eps)]}\right\}.
\]
The first bound holds for every module $\ell$; the second for every such $a$.
\end{proposition}
\begin{proof}
All factors except $U_\ell+\eps$ in $G(U)^L$ are at most $1+\eps$, giving the first bound. The nonnegative deficits
$\log[(1+\eps)/(U_\ell+\eps)]$ average to $\log[(1+\eps)/G(U)]$.
Each module counted in $f_a$ contributes at least $\log[(1+\eps)/(a+\eps)]$; summing proves the second bound.
\end{proof}

\subsection{Output responsiveness and local adaptation}\label{app:auxiliary-proofs-new}
The first proof asks how much a \ac{ReLU} unit's bias sensitivity varies across inputs. The second asks whether a collection of these sensitivities can fit the remaining prediction error. The derivatives $d_j$ determine their scale, the covariance condition ensures sufficiently distinct adjustments, and their correlation with the error determines the achievable improvement.
\begin{proof}[Proof of Proposition~\ref{prop:response-new}]
Recall that $T_j=g_jd_j$. On the inactive state it is zero; on the active state it equals $d_j$. Its first and second moments are therefore
$\E T_j=p_j\bar d_j$ and $\E T_j^2=p_j(\varsigma_j^2+\bar d_j^2)$. Subtracting $(\E T_j)^2$ proves the variance identity. The proposed lower bound is $p_j(1-p_j)(\varsigma_j^2+\bar d_j^2)$; the difference from the variance is $p_j^2\varsigma_j^2\ge0$. Using the bound $\E[d_j^2\mid g_j=1]\ge a^2$ and $p_j(1-p_j)\ge u_j/4$ gives the coordinate bound. Summing proves the module bound; constant coordinates have $u_j=0$ and nonnegative variance.
\end{proof}

\begin{proof}[Proof of Theorem~\ref{thm:adaptation-new}]
First count the selected units. Their utilizations are at most one, while all unselected utilizations are below $U/2$. Hence $nU=\sum_ju_j\le m+(n-m)U/2$. Rearranging gives $m\ge nU/(2-U)$. Next bound the response strength: every selected coordinate has $0<p_j<1$ and
$Q_{jj}\ge a^2u_j/4\ge a^2U/8$. Thus
$Q\succeq\kappa D\succeq\mu I_m$.
Expanding gives
$\mathcal L(\beta)=\E r^2/2-\zeta^\top\beta+\beta^\top Q\beta/2$.
The minimizer is $\beta_\star=Q^{-1}\zeta$, and
$\mathcal L(\beta)-\mathcal L_\star=(\beta-\beta_\star)^\top Q(\beta-\beta_\star)/2$.
For convergence, write the update error as $\beta_{t+1}-\beta_\star=(I-\eta Q)(\beta_t-\beta_\star)$. Each eigencomponent is multiplied by $1-\eta\sigma\in[0,1-\eta\mu]$, where $\sigma$ is the corresponding eigenvalue. The displayed loss gap is a sum of squared eigencomponents weighted by their eigenvalues; after $t$ steps, every term is bounded by $(1-\eta\mu)^{2t}$ times its initial value. This proves contraction. Substituting $\beta_\star=Q^{-1}\zeta$ into the expanded loss gives the attainable improvement $\zeta^\top Q^{-1}\zeta/2$.
\end{proof}
To see when these hypotheses hold, consider a final hidden \ac{ReLU} module with independent gates and fixed output weights satisfying $|w_j|\ge a$. Then $Q$ is diagonal and $\kappa=1$. More generally, a selected tangent correlation matrix with off-diagonal absolute row sums at most $1-\kappa$ meets the condition: bounding its cross terms by $2|v_jv_k|\le v_j^2+v_k^2$ gives $v^\top D^{-1/2}QD^{-1/2}v\ge\kappa\|v\|^2$. The theorem therefore concerns linear nonredundancy of the responses; statistical independence is one sufficient special case.

Across $L$ modules satisfying the theorem, let $m_\ell$ be the subset sizes and $\mu_\ell=\kappa_\ell a_\ell^2U_\ell/8$. Multiplication yields
\[
\left(\prod_\ell\frac{m_\ell}{n_\ell}\right)^{1/L}
\ge\frac{G_0(U)}{\{\prod_\ell(2-U_\ell)\}^{1/L}}
\ge\frac{G_0(U)}2
\]
and $(\prod_\ell\mu_\ell)^{1/L}=\tfrac18G_0(U)(\prod_\ell\kappa_\ell a_\ell^2)^{1/L}$.

\subsection{Smooth activations}\label{app:smooth-new}\label{app:local-cell-new}
For \ac{ReLU}, an inactive gate makes its bias sensitivity zero. With a smooth activation such as \ac{GELU} or SiLU, both signs can have nonzero sensitivity. We therefore compare the mean output sensitivity when the response is positive with its mean when it is nonpositive. If those means differ by $\Delta_j$, using both states guarantees at least $p_j(1-p_j)\Delta_j^2$ sensitivity variance. Each binary state is paired here with a specified, independently adjustable parameter coordinate, so the output sensitivity has a definite meaning.

\begin{proposition}[Threshold-state response contrast]\label{prop:contrast-new}
Let $g_j\in\{0,1\}$ have $0<p_j=\Prob(g_j=1)<1$, and let $T_j=\partial f/\partial\theta_j$ be a square-integrable scalar tangent response. Define
$\Delta_j=\E[T_j\mid g_j=1]-\E[T_j\mid g_j=0]$. Then
\[
\operatorname{Var}(T_j)\ge p_j(1-p_j)\Delta_j^2
\ge\frac{u_j\Delta_j^2}{4}.
\]
If $|\Delta_j|\ge a>0$ on the selected coordinates of Theorem~\ref{thm:adaptation-new}, its dimension, covariance, and quadratic-contraction conclusions hold with this contrast assumption in place of the \ac{ReLU} bound on $\E[d_j^2\mid g_j=1]$.
\end{proposition}
\begin{proof}
The law of total variance gives
\[
\operatorname{Var}(T_j)
=\E[\operatorname{Var}(T_j\mid g_j)]
+p_j(1-p_j)\Delta_j^2.
\]
The first term is nonnegative, and $p_j(1-p_j)\ge u_j/4$. The main theorem uses the bound on $\E[d_j^2\mid g_j=1]$ only to lower-bound the response variances by $a^2u_j/4$, which is precisely the new bound.
\end{proof}
For a final hidden unit with fixed scalar output weight $w$, smooth activation $\varphi$, and a direct bias, $T=w\varphi'(Z)$. Consider a symmetric preactivation distribution with $\Prob(Z=0)=0$. Exact \ac{GELU}, $\varphi(z)=z\Phi(z)$ with standard normal distribution function $\Phi$, and SiLU, $\varphi(z)=z/(1+e^{-z})$, both satisfy
$\varphi'(-z)=1-\varphi'(z)$ and $\varphi'(z)>1/2$ for $z>0$, by differentiation. Therefore $\Delta=w\{2\E[\varphi'(Z)\mid Z>0]-1\}$. This contrast is nonzero for $w\ne0$. It supplies a concrete smooth-activation instance of the sufficient condition. Its magnitude still matters: scaling $Z$ toward zero preserves $U=1$ while the contrast approaches zero, since these bounded derivatives converge to $1/2$. For Tanh, the derivative is even, and symmetric preactivations give zero conditional-mean contrast.

\section{Measurement, estimation and acquisition}\label{app:measurement}
Measuring $G$ requires choosing which activations to record and which inputs to compare. This appendix makes those choices explicit, then asks how a finite observation set affects the measurement. The last subsections examine the numerical constant and the monitoring choices of the benchmark. Uncertainty in selection gains across tasks is a different question, addressed in Appendix~\ref{app:uncertainty-new}.

\subsection{Observation axes and the recorded statistic}\label{app:monitoring-new}
For a tensor with shape $B\times C\times H\times W$, we reshape the responses to $B\times(CHW)$ and count states across images within each column. Each column fixes one channel and one spatial position; the module utilization averages these coordinate utilizations. Reproducing $U$ therefore requires both a named tensor and a specified observation axis. The conventions below define those choices in the executed benchmark. A hook is the callback that captures a module's tensor during a forward pass; code names identify the modules.
\acs{CNN} hooks are C1: \texttt{layer1} through \texttt{layer4} and \texttt{avgpool}; C2: four dense blocks; C3: \texttt{features.1} through \texttt{features.7} and \texttt{avgpool}; C4: feature modules 1, 2, 4, 7, 14, and 18. \acs{MLP} hooks record every hidden linear preactivation. \acs{ViT} hooks enumerate feed-forward input expansions; the leading batch axis supplies observations and remaining axes, including token positions, are flattened as features. \acs{NLP} patterns are \texttt{gate\_proj}, \texttt{c\_fc}, T5 input projections, \texttt{intermediate.dense}, \texttt{fc1}, and \texttt{dense\_h\_to\_4h}. The language analysis uses token-based utilization: valid token rows supply observations, with deterministic evenly spaced subsampling when the configured cap applies. Separately logged sequence summaries have a different observation axis. Each convention follows the layout exposed by the hooked tensor; because selection ranks candidates within one task, every candidate shares the same convention. \acs{RL} monitors encountered policy linear/convolutional tensors in stable module order.
The recorded statistic uses the most balanced possible split as its denominator. For odd observation counts, this differs from substituting the observed frequency into $2\min(p,1-p)$. For example, at $B=3$ and $p=0.25$, population utilization is $0.5$, expected plug-in utilization is $0.375$, and expected recorded utilization is $0.5625$. The multiplier $\omega_B$ in Section~\ref{sec:computation-new} explains this difference. The following guarantees concern the corrected plug-in statistic; selection retains the recorded values.

\subsection{Finite-sample reliability and averaging}\label{app:estimation-new}\label{app:stability-new}
Hold the network fixed and imagine drawing repeated batches from the same input distribution. We now compare the measured utilization with its population value. A finite batch may miss rare states, causing a downward bias in the plug-in estimate. We bound that bias first for one coordinate and then for $G$, and finally explain why $G$ is computed separately within each seed before averaging.
\begin{proposition}[Plug-in utilization error]\label{prop:bias-new}
For $B$ independent Bernoulli observations with success probability $p$, let $\widehat p=n^+/B$. Then
\[
0\le\psi(p)-\E\psi(\widehat p)\le B^{-1/2},
\qquad \psi(\widehat p)\longrightarrow\psi(p)\quad\text{almost surely}.
\]
\end{proposition}
\begin{proof}
The function $\psi(p)=2\min(p,1-p)$ is concave, and $\E\widehat p=p$, so Jensen's inequality gives $\E\psi(\widehat p)\le\psi(p)$. Its value changes by at most twice the change in $p$. Thus the bias is at most $2\E|\widehat p-p|$. By Cauchy--Schwarz and the binomial variance, this is at most $2\sqrt{p(1-p)/B}\le B^{-1/2}$. Finally, the strong law gives $\widehat p\to p$ almost surely, and continuity of $\psi$ gives the stated convergence.
\end{proof}
The bound holds for any $B\ge2$, including odd batches, and after averaging over coordinates. In the notation of Section~\ref{sec:computation-new}, it applies to $\widetilde U$. The recorded value satisfies $\widehat U=\omega_B\widetilde U$; its expected difference from $U$ therefore lies between $-\omega_B/\sqrt B$ and $(\omega_B-1)U$. This follows by multiplying $U-B^{-1/2}\le\E\widetilde U\le U$ by $\omega_B$ and subtracting $U$. Since $\omega_B\to1$, the recorded quantity is consistent as well. Its normalization preserves the attainable unit maximum used in the archived experiments.

\begin{proposition}[Conservative geometric estimate]\label{prop:gm-bias-new}
For a fixed per-observation network map observed on an independent, identically distributed batch of any size $B\ge2$, let $\widetilde U$ be the plug-in profile and $U$ its population profile. Batch-dependent normalization is held fixed. Then $\E G(\widetilde U)\le G(U)$. For fixed $L$, fixed module widths, and fixed $\eps>0$, both $G(\widetilde U)$ and the recorded $G(\widehat U)$ converge almost surely to $G(U)$ as batch size grows.
\end{proposition}
\begin{proof}
The geometric mean is concave on positive vectors. Explicitly, for $v_\ell>0$ and a direction $\nu$, its Hessian quadratic form is
\[
\frac{\{\prod_\ell v_\ell\}^{1/L}}{L^2}
\left\{\left(\sum_\ell\frac{\nu_\ell}{v_\ell}\right)^2
-L\sum_\ell\left(\frac{\nu_\ell}{v_\ell}\right)^2\right\}\le0
\]
by Cauchy--Schwarz. Translation by $\eps$ preserves concavity.
Jensen gives $\E G(\widetilde U)\le G(\E\widetilde U)$. Proposition~\ref{prop:bias-new} gives $\E\widetilde U_\ell\le U_\ell$ for every batch size. Coordinatewise monotonicity of $G$ proves the inequality. Coordinatewise strong laws and continuity prove plug-in consistency; $\omega_B\to1$ proves recorded consistency. More generally, if modules have recorded factors $\omega_{B_\ell}$, the same argument gives $\E G(\widehat U)\le G((\omega_{B_\ell}U_\ell)_\ell)$. This bound retains the odd-batch scaling.
\end{proof}
\paragraph{Averaging run-level signals.}\label{app:averaging}
Consider two seeds with module utilizations $(0.1,0.9)$ and $(0.9,0.1)$. Each network has $G_0=0.3$, so averaging its $G$ values gives $0.3$. Averaging the profiles first gives $(0.5,0.5)$ and $G_0=0.5$, concealing the low-utilization module in each run. In general, profiles $(a,b)$ and $(b,a)$ with $a<b$ both have $G=\sqrt{(a+\eps)(b+\eps)}$, whereas their average profile gives $(a+b)/2+\eps$, a strictly larger value. We therefore compute $G$ per seed, then average the scalars as specified in the selector.

\subsection{Numerical stability}\label{app:epsilon-new}
The logarithmic calculation of $G$ is sensitive to relative changes near zero. We bound this sensitivity, then report the epsilon ablation using the unchanged selection rule.
Suppose two measurements of the same modules give profiles $u$ and $v$. We want to bound how their differences affect the log aggregate. Near zero, the logarithm amplifies a relative change: replacing $10^{-6}$ by $2\cdot10^{-6}$ changes its logarithm by $\log2$, despite the small absolute difference. A positive \emph{lower} bound on the shifted coordinates therefore matters. If all are at least $u_{\min}>0$, the mean-value theorem yields
\[
|\log G(u)-\log G(v)|\le\frac1{Lu_{\min}}\sum_\ell|u_\ell-v_\ell|.
\]
Indeed, each derivative of $\log G$ is $1/[L(U_\ell+\eps)]$, bounded by $1/(Lu_{\min})$ along the segment. This explains why measurement reliability near very small utilization matters.
Among 4,416 eligible run--prefix profiles, 1,139 layer entries are exactly zero and 11 profiles are all zero. Table~\ref{tab:epsilon-new} computes $G$ within each seed before averaging, using coefficient $1/2$. Constants from $10^{-12}$ through $10^{-6}$ give mean regrets between $2.83\%$ and $2.87\%$. Their close values quantify numerical robustness, including score ties sensitive to small perturbations. At zero, zero-containing profiles have geometric mean zero, giving mean regret $2.92\%$ versus $2.84\%$. The implemented $\eps=10^{-8}$ preserves a positive logarithm argument and fine ordering near zero.
\begin{table}[!htb]\centering\small
\caption{Epsilon sensitivity with the fixed half-weight coefficient. Every regret column is a range percentage; zero uses the unregularized geometric mean.}
\label{tab:epsilon-new}
\begin{tabular*}{\linewidth}{@{\extracolsep{\fill}}lcccc@{}}
\toprule
$\eps$ & Mean & \acs{CVaR}$_{25}$ & \acs{CVaR}$_5$ & Worst \\
\midrule
$0$ & 2.92 & 11.25 & 31.38 & 69.30 \\
$10^{-12}$ & 2.87 & 11.07 & 31.33 & 69.30 \\
$10^{-10}$ & 2.87 & 11.07 & 31.33 & 69.30 \\
$10^{-8}$ & 2.84 & 10.94 & 31.27 & 69.30 \\
$10^{-6}$ & 2.83 & 10.90 & 31.27 & 69.30 \\
$10^{-4}$ & 3.07 & 11.86 & 34.48 & 89.21 \\
$10^{-2}$ & 3.30 & 12.72 & 36.71 & 89.21 \\
\bottomrule
\end{tabular*}

\end{table}

\subsection{Monitoring choices in the benchmark networks}\label{app:acquisition-partition-new}
To check whether the monitored global-pooling output explains the smaller \acs{CNN} gains, we recompute $G$ after removing the named \texttt{avgpool} hook in C1 and C3, keeping all other profiles, seeds, objectives, prefixes and the half-weight score fixed. C2 and C4 have no such hook and provide unchanged controls. Table~\ref{tab:cnn-hooks-new} shows worse selection after this removal, particularly on C1. The hooks were fixed in the training code before any run was executed, so this check is an ablation of that choice.
\begin{table}[!htb]\centering\small
\caption{Offline \acs{CNN} hook check. Mean range regret (\%) over sixteen decisions per task. Only the named global-pooling hook is removed.}\label{tab:cnn-hooks-new}

\begin{tabular*}{\linewidth}{@{\extracolsep{\fill}}lccc@{}}
\toprule
Task & Evaluation & $G$ & $G$ without avgpool \\
\midrule
C1: ResNet-34 & 2.53 & 2.17 & 4.62 \\
C2: DenseNet-121 & 0.61 & 0.41 & 0.41 \\
C3: EfficientNet-B0 & 0.54 & 0.56 & 0.70 \\
C4: MobileNetV2 & 0.65 & 0.85 & 0.85 \\
\bottomrule
\end{tabular*}

\end{table}
\section{Benchmark specification and reproducibility}\label{app:reproduction-new}
This appendix explains how to repeat the benchmark and its comparisons. It specifies which models were trained, which hyperparameters varied, which records were saved and how each selector reads those records. It then gives the promotion-replay rules and the steps for reproducing the numerical outputs. Appendix~\ref{app:monitoring-new} specifies activation measurement axes. The small-network mechanism study has a separate protocol in Appendix~\ref{app:local-protocol-new}.

\subsection{Tasks, architectures and training budgets}\label{app:architectures-new}
The catalog fixes which prediction or control problem each architecture solves and the resources allotted to each run.
Tables~\ref{tab:experiment-catalog}--\ref{tab:rl-catalog} specify the architecture and task inventory. The accompanying resolved-configuration archive contains the exact recorded configuration text for all 1,104 runs, its original relative path, and its SHA-256 digest. It includes per-device batch size, accumulation, tokenizer/model options, dataset split definitions, optimizer settings, hook patterns, augmentation parameters, and run-specific overrides. Recorded configurations and executed source define implementation details more precisely than architecture family names alone. The tables report \ac{BS}; the search grids specify \acs{LR} and \ac{WD}. The \acs{RL} methods are \acs{PPO}, \ac{DQN} and \ac{SAC}.

\begin{table}[!htb]
\centering\small
\caption{Supervised vision and \acs{MLP} experiments. \acs{BS} is effective batch size; \(L\) is the number of monitored layers.}
\label{tab:experiment-catalog}
\begin{tabular*}{\linewidth}{@{\extracolsep{\fill}}lllcccc@{}}
\toprule
ID & Architecture & Dataset & Epochs & \acs{BS} & Input & \(L\) \\
\midrule
C1 & ResNet-34 & ImageNet-100 & 60 & 256 & \(224^2\) & 5 \\
C2 & DenseNet-121 & Tiny ImageNet & 80 & 256 & \(64^2\) & 4 \\
C3 & EfficientNet-B0 & Stanford Cars & 120 & 128 & \(224^2\) & 8 \\
C4 & MobileNetV2 & Food-101 & 80 & 256 & \(224^2\) & 6 \\
\addlinespace
V1 & \acs{ViT}-Tiny/16, pretrained & CIFAR-100 & 50 & 128 & \(224^2\) & 12 \\
V2 & Swin-Tiny, pretrained & Flowers-102 & 80 & 128 & \(224^2\) & 12 \\
V3 & MobileViT-XS, pretrained & Oxford-IIIT Pet & 60 & 128 & \(224^2\) & 9 \\
\addlinespace
M1 & \acs{MLP} \(512,256\) & Fashion-MNIST & 80 & 256 & 784 & 2 \\
M2 & \acs{MLP} \(2048,1024,512\) & CIFAR-10 & 120 & 256 & 3,072 & 3 \\
M3 & \acs{MLP} \(512,256,128\) & UCI HAR & 100 & 128 & 561 & 3 \\
M4 & \acs{MLP} \(1024,512,256\) & Covertype & 30 & 512 & 54 & 3 \\
\bottomrule
\end{tabular*}
\end{table}
\begin{table}[!htb]
\centering\small
\caption{Language experiments. P rows train from scratch and F rows fine-tune pretrained checkpoints; LM is causal language modelling, GA gradient accumulation and \(L\) the number of monitored layers. P1--P3 and F3 use cosine decay with 3\% warmup, F1--F2 linear decay with 6\% warmup. All runs use AdamW with \(\beta=(0.95,0.95)\), unit gradient clipping, and three seeds. P2 uses the nanoGPT implementation of GPT-2, listed as nanoGPT in Table~\ref{tab:all-experiments-new}.}
\label{tab:nlp-catalog}
\begin{tabular*}{\linewidth}{@{\extracolsep{\fill}}lllcccc@{}}
\toprule
ID & Model & Data / task & Steps & \acs{BS}\(\times\)GA & Length & \(L\) \\
\midrule
P1 & LLaMA, \(d=512\) & C4 LM & 30k & \(8\times8\) & 512 & 8 \\
P2 & GPT-2, \(d=384\) & WikiText-103 LM & 30k & \(8\times8\) & 512 & 6 \\
P3 & T5, \(d=512\) & BookCorpus denoising & 30k & \(4\times16\) & 512/128 & 12 \\
F1 & RoBERTa-base & MNLI & 20k & \(16\times2\) & 128 & 12 \\
F2 & BART-base & XSum & 20k & \(4\times8\) & 512/64 & 12 \\
F3 & Pythia-160M & PubMed LM & 20k & \(4\times16\) & 512 & 12 \\
\bottomrule
\end{tabular*}
\end{table}
\begin{table}[!htb]
\centering\small
\caption{Reinforcement-learning experiments. Every environment uses the common 16-value \acs{LR} grid and three seeds. R1--R2 also record the probe, but their selector uses rollout observations; R3--R6 use the probe.}
\label{tab:rl-catalog}
\begin{tabular*}{\linewidth}{@{\extracolsep{\fill}}lllccc@{}}
\toprule
ID & Algorithm & Environment & Timesteps & Probe size & Eval. episodes \\
\midrule
R1 & \acs{PPO} & LunarLander-v3 & 300k & 2,048 & 10 \\
R2 & \acs{PPO} & MiniGrid-DoorKey-6x6-v0 & 500k & 2,048 & 10 \\
R3 & \acs{DQN} & MinAtar-Breakout & 1M & 2,048 & 10 \\
R4 & \acs{DQN} & MinAtar-Seaquest & 1M & 2,048 & 10 \\
R5 & \acs{SAC} & HalfCheetah-v4 & 500k & 2,048 & 5 \\
R6 & \acs{SAC} & Hopper-v4 & 500k & 2,048 & 5 \\
\bottomrule
\end{tabular*}
\end{table}

\FloatBarrier

The four \acsp{MLP} use hidden widths $(512,256)$, $(2048,1024,512)$, $(512,256,128)$, and $(1024,512,256)$, respectively, with \ac{ReLU} hidden activations. Their dropout probabilities are $(0.1,0.1)$, $(0.2,0.2,0.1)$, $(0.1,0.1,0)$, and $(0.1,0.1,0)$. The \acsp{CNN} use their torchvision architecture definitions from random initialization. Supervised vision transformers load their configured pretrained weights. Classification uses cross-entropy with configured label smoothing 0.1. Native backbone activations are retained; utilization is always computed by thresholding the actual hooked tensors at zero.

\acs{CNN}, \acs{ViT}, and \acs{MLP} training use AdamW with $\beta=(0.9,0.999)$, 5\% warmup and cosine decay as implemented by the family runners. \acs{NLP} uses AdamW with $\beta_1=\beta_2=0.95$ and gradient clipping at one, confirmed in all 288 resolved language configurations and the executed optimizer constructors. Tied memories have empirical support in language training (\citealp{orvieto2025sauce}) and a distinct memory-mismatch interpretation (\citealp{fernandez2026adam}); these references contextualize the recorded optimizer setting. Scratch language models use 3\% warmup; RoBERTa and BART use 6\%. Effective batch size equals per-device batch size times accumulation; for example C1 uses per-device 64 for effective 256, while V1 uses per-device 32 for effective 128.

Supervised vision uses random resized crops and horizontal flips with configured image normalization, and deterministic evaluation transforms. CIFAR \acs{MLP} training uses random cropping with four-pixel padding and horizontal flipping. Tabular holdouts and normalization are defined by the seeded dataset loaders. C3, C4, V1 and V3 reuse official train/test splits for the benchmark's train/evaluation roles. The full configuration archive identifies these roles explicitly.

P1 is a scratch eight-layer LLaMA-style model with width 512 and intermediate width 1376, using the configured GPT-2 tokenizer and C4 English. P2 is a scratch six-layer GPT-2-style model with width 384. P3 is a six-encoder/six-decoder T5-style model with width 512 and span corruption of density 0.15 and mean span length three. F1--F3 initialize RoBERTa-base, BART-base, and Pythia-160M from their configured pretrained checkpoints. The archived run files contain sequence lengths, tokenizer choices, stream/shuffle options, validation subsets, and selected \acs{LR}/\acs{WD}/seed.

\acs{PPO} uses eight environments, $\gamma=0.99$, GAE $0.95$, clipping $0.2$, and gradient norm limit $0.5$. R1 uses 1,024 rollout steps, ten update epochs, and a two-layer 64-unit actor and value architecture with Tanh. R2 uses 256 rollout steps, four epochs, and entropy coefficient 0.01. \acs{DQN} uses a 100,000-transition replay buffer, 5,000 learning-start steps, batch 32, update interval four, target-update interval 1,000, and final exploration 0.01. \acs{SAC} uses the configured two-layer 256-unit networks, a one-million-transition buffer, 10,000 learning-start steps, batch 256, and Polyak coefficient 0.005. Exact per-environment settings accompany the archive and follow \acs{PPO} (\citealp{schulman2017ppo}), \acs{DQN} (\citealp{mnih2015dqn}), and \acs{SAC} (\citealp{haarnoja2018sac}).

\subsection{Search spaces, seeds and eligibility}\label{app:grids-new}
Within each experiment, candidate runs use the same model and training protocol while varying the learning rate, weight decay where applicable, and seed. The table below lists the searched values and full training budgets. The eligibility rule ensures that every compared selector sees the same complete seed groups.
Table~\ref{tab:observed-grids-new} is generated from the run inventory. Each row uses seeds $0,1,2$. Resource units are optimizer updates for \acs{CNN}, \acs{MLP}, \acs{ViT} and \acs{NLP}, and environment timesteps for \acs{RL}. N/A weight decay identifies the \acs{RL} \acs{LR}-only grid. All six \acs{RL} tasks share the same 16 learning rates: 1e-05, 1.5e-05, 2.2e-05, 3.2e-05, 4.6e-05, 6.8e-05, 0.0001, 0.00015, 0.00022, 0.00032, 0.00046, 0.00068, 0.001, 0.0015, 0.0022, 0.003. All 368 nominal configurations have complete utilization records for their three seeds and enter the strict matched configuration analysis.
\begingroup\small\setlength{\LTleft}{0pt}\setlength{\LTright}{0pt}

\begin{longtable}{@{\extracolsep{\fill}}lccc@{}}
\caption{Exact observed hyperparameter grids and nominal resource budgets. Experiment IDs follow Tables~\ref{tab:experiment-catalog}--\ref{tab:rl-catalog}.}\label{tab:observed-grids-new}\\[4pt]
\toprule
Experiment & Learning rates & Weight decays & Budget \\
\midrule
\endfirsthead
\toprule
Experiment & Learning rates & Weight decays & Budget \\
\midrule
\endhead
C1 & 0.0001, 0.0003, 0.001, 0.003 & 0, 0.0001, 0.001, 0.01 & 29640 \\
C2 & 0.0001, 0.0003, 0.001, 0.003 & 0, 0.0001, 0.001, 0.01 & 31200 \\
C3 & 0.0001, 0.0003, 0.001, 0.003 & 0, 0.0001, 0.001, 0.01 & 7560 \\
C4 & 0.0001, 0.0003, 0.001, 0.003 & 0, 0.0001, 0.001, 0.01 & 23600 \\
M1 & 0.0001, 0.0003, 0.001, 0.003 & 0, 1e-05, 0.0001, 0.001 & 16800 \\
M2 & 3e-05, 0.0001, 0.0003, 0.001 & 0, 1e-05, 0.0001, 0.001 & 21000 \\
M3 & 0.0001, 0.0003, 0.001, 0.003 & 0, 1e-05, 0.0001, 0.001 & 4800 \\
M4 & 0.0001, 0.0003, 0.001, 0.003 & 0, 1e-05, 0.0001, 0.001 & 23820 \\
F1 & 5e-06, 1e-05, 3e-05, 0.0001 & 0, 0.01, 0.05, 0.3 & 20000 \\
F2 & 5e-06, 1e-05, 3e-05, 0.0001 & 0, 0.01, 0.05, 0.3 & 20000 \\
F3 & 1e-05, 4e-05, 0.0001, 0.0005 & 0, 0.01, 0.05, 0.3 & 20000 \\
P1 & 0.0001, 0.0003, 0.0008, 0.002 & 0, 0.01, 0.03, 0.1 & 30000 \\
P2 & 0.0001, 0.0003, 0.001, 0.003 & 0, 0.01, 0.03, 0.1 & 30000 \\
P3 & 0.0001, 0.0003, 0.0008, 0.002 & 0, 0.01, 0.03, 0.1 & 30000 \\
R1 & common \acs{RL} grid & N/A & 300000 \\
R2 & common \acs{RL} grid & N/A & 500000 \\
R3 & common \acs{RL} grid & N/A & 1000000 \\
R4 & common \acs{RL} grid & N/A & 1000000 \\
R5 & common \acs{RL} grid & N/A & 500000 \\
R6 & common \acs{RL} grid & N/A & 500000 \\
V1 & 1e-05, 3e-05, 0.0001, 0.0003 & 0, 0.001, 0.01, 0.05 & 19500 \\
V2 & 1e-05, 3e-05, 0.0001, 0.0003 & 0, 0.001, 0.01, 0.05 & 560 \\
V3 & 1e-05, 3e-05, 0.0001, 0.0003 & 0, 0.001, 0.01, 0.05 & 1680 \\
\bottomrule
\end{longtable}

\endgroup

\subsection{Recorded artifacts, objectives and checkpoint lookup}\label{app:run-contract-new}
A saved full trajectory contains information from before and after an early decision. Replaying that decision correctly means reading only records available at its cutoff. Full-budget records are then used to judge the outcome. We specify those two roles separately, including the objective fields, recorded steps and handling of concatenated histories.
Vision and \acs{MLP} classification use the stated architectures and cross-entropy objective. Vision uses a five-percent cosine warmup; language uses the per-model schedules in Table~\ref{tab:nlp-catalog}; \acs{RL} uses the method-specific update cycle above. Automatic mixed precision selects BF16 or FP16 when supported. In AdamW training, decay is applied to matrix weights while biases and normalization parameters receive zero decay. Effective batch and accumulation are retained. Streaming language tasks record their shuffle-buffer and validation-subset settings. The nominal budget in Table~\ref{tab:observed-grids-new} is in optimizer updates except for \acs{RL}, where it is in environment timesteps.

The oracle searches each seed's recorded evaluation stream within its nominal budget, takes its best oriented value, and averages those three values at a fixed configuration. Last-checkpoint and training-loss values remain separate audit fields. At a requested prefix, each signal uses its own latest checkpoint at or before the cutoff. The one-shot selector observes all three seeds of every eligible configuration to the requested fidelity and continues all three seeds of each selected configuration. \acs{ASHA} decides on single runs.

The requested fidelity grid is
\[\{0.01,0.02,0.05,0.10,0.15,0.20,0.30,0.45,0.50,0.60,0.75,1\}.\]
The run inventory retains exact checkpoint arrays and resource resolution. Each lookup uses the last observed checkpoint at or before the requested resource, separately for each signal. \acs{NLP} utilization is recorded every 30 optimizer steps in P1--P3 and every 20 in F1--F3; complete validation occurs every 1,500 and 1,000 steps, respectively. The inventory supplies the other families' recorded arrays.

Profiles describe actual monitored modules, including branch-specific roles and smooth-activation response codes. Concatenated histories retain their final monotonic segment. Duplicate same-step callbacks preserve file ordering for current-value lookup. The oracle searches evaluations within the nominal budget; \acs{PPO} rollout overshoot is clipped by that budget. Numerical comparisons use finite objectives on common candidate sets. The audit keeps failed and partial directories apart from completed runs.

\subsection{Comparator implementations and coefficient selection}\label{app:comparators}
A diagnostic becomes a selector only after we specify whether larger or smaller values are preferred, how it combines with Evaluation and which candidates have the required records. These details determine the comparisons in Section~\ref{sec:competitive-new}. The following rules make each decision reproducible.
For $K\in\{1,3,5,10\}$, the design gives $23\times4\times4=368$ decisions. The reference ranks Evaluation alone. Auxiliary controls retain Evaluation and add the rank of the named diagnostic. Each control uses the coefficient minimizing mean regret on its complete support over the common grid $\lambda\in\{0,1/8,1/4,1/3,1/2,2/3,3/4,1\}$; the selected values appear in Tables~\ref{tab:main-new} and~\ref{tab:matched-new}. The primary $G$ correction uses $1/2$. Smaller optimization norms and sparsity, and larger geometric utilization and effective rank, receive better auxiliary ranks. Curve controls rank the best observed prefix or a linear extrapolation fitted to the observed prefix, or combine their ranks with current Evaluation. Partial-coverage controls use matched support in Section~\ref{sec:competitive-new}.

RankMe (\citealp{garrido2023rankme}) assesses representations using entropy-based effective rank and favors larger ranks for hyperparameter selection. The available logs contain a \emph{centered effective-rank variant}: singular values of feature matrix $Z-\mathbf1\bar Z^\top$ are normalized by their sum, then their entropy is exponentiated. Its benchmark score is $\pi(e)+\lambda\pi(-\mathrm{effective\ rank})$. Centering and the combined evaluation score are explicit adaptations of the published diagnostic. Its coefficient is selected likewise and shared within its block.
\acs{LC-PFN} uses the supplied model \texttt{pfn\_\allowbreak EPOCH1000\_\allowbreak EMSIZE512\_\allowbreak NLAYERS6\_\allowbreak NBUCKETS1000}. Each run contributes only observations at normalized time at most $\tau$; prefixes longer than 100 observations are deterministically subsampled at evenly spaced indices. The supplied normalization has unbounded hard limits and soft limits from the minimum and maximum observed in the prefix. Prediction targets time one; three per-seed predictions are then averaged. Prefixes with fewer than three finite observations use their last observation. Among 1,472 eligible configuration--prefix rows, 48 contain at least one fallback seed.
Its selection and terminal-objective results appear in Section~\ref{sec:competitive-new} and Appendix~\ref{app:objective-robustness-new}, Table~\ref{tab:objective-robustness-new}.

\subsection{Multi-fidelity replay protocols}\label{app:replays-new}
A promotion replay reconstructs a sequence of decisions from saved runs: candidates receive an initial budget, some are continued, and later records reveal their outcomes. In each pair, Evaluation and Evaluation plus $G$ use the same candidate streams and resource rules. Changing the score can change which runs survive and, for \acs{ASHA}, subsequent worker availability. The settings below specify those events and how repeated replays are averaged.
\acs{ASHA} retains all 1,104 runs with the four rung records; its ranking helper assigns missing auxiliary values a worst rank. Evaluation and $G$ share exactly the same pool within each replay. These conventions preserve the replay protocols independently of the strict three-seed pool. Ranks are recomputed on the available rung observations with the fixed score in Eq.~\eqref{eq:primary-new}.

Hyperband and \acs{BOHB}-style replay use three brackets, each a group of candidates with a specified initial budget and continuation schedule. The brackets start with 9, 5 and 3 candidates. Their resource sequences are $(0.10,0.30,1)$, $(0.30,1)$ and $(1)$, rounding theoretical resources $(1/9,1/3,1)$ down to the available grid. Each bracket accounts for its own cumulative work. Random streams use NumPy seeds $1{,}000{,}000$ to $1{,}000{,}199$, one per repetition. In the \acs{BOHB}-style pair, proposed configurations are fixed and shared, so the comparison isolates their promotion scores.

The frozen proposer uses factorized categorical densities over the observed \acs{LR} and \acs{WD} levels, with add-one smoothing and the best $20\%$ of its observation history forming the good group. It samples uniformly until six configurations have been observed, then uses uniform exploration with probability $1/3$ and the density ratio otherwise. Its seed is the repetition index. Configurations are distinct within each bracket; the history retains each queried configuration's most recently acquired bracket-entry evaluation. Both promotion policies receive these same streams, making the comparison a controlled intervention on promotion scoring.

\acs{ASHA} uses rungs $(0.05,0.15,0.45,1)$ and 100 paired permutations. An arriving rung is compared with observations accumulated there. The current arrival is promoted if fewer than three observations exist or it belongs to the best $\lceil n/3\rceil$, with stable identity ties. Completion times combine recorded incremental durations and worker availability. Total step cost can differ between scores as survivor paths change. Recorded durations represent the source hardware and instrumentation; the event replay uses that fixed timing model for each paired policy.

Promotion results first average repetitions within each experiment. Their empirical \acs{CVaR}$_{25}$ and \acs{CVaR}$_5$ therefore average the six and two largest task means, respectively. One-shot tails instead use the 368 continuation-decision cells. Each table applies its stated unit identically to both selectors.

\subsection{Release and numerical reproduction}\label{app:release-new}
The code release is associated with \url{https://github.com/AlbertoFdezHdez/ActivationStatesForHyperparameterSelection} and archived on Zenodo (\citealp{fernandez2026release}). It contains the decision inputs, run inventory, all 1,104 resolved configurations, executed family training implementations, and the programs for the article's analyses. OpenAI Codex and Anthropic Claude assisted with code development and offline analysis scripts; the authors reviewed all released programs, whose outputs are checked against the expected numerical values in the release. The scope manifest fixes 23 experiments, 368 eligible configurations and 368 primary cells. Input hashes and expected outputs allow the reported numbers to be verified. From a fresh directory, install the pinned analysis dependencies and run the supplied reproduction entry point: it rebuilds the candidate tables available at each cutoff, seed groups, fixed-rule decisions, coefficient and epsilon analyses, uncertainty summaries and figures, then compares them with the expected outputs. An optional replay mode recomputes the 100/200 paired promotion repetitions instead of aggregating supplied promotion cells. The CPU mechanism study has separate rerun and summary-only entry points. Full training additionally uses the family-specific dependencies and resolved configuration of the requested run.

The PDF gives the model, optimizer, data, measurement and replay settings; the release supplies their literal configuration and implementation. The numerical regret denominator includes $10^{-12}$ for stability, with equal-objective sets assigned zero regret.

\section{Controlled functional-mechanism study}\label{app:local-study-new}
Section~\ref{sec:mechanism-new} asks whether the local theory predicts actual corrections to a network's output. This appendix explains the test: train small regressors, measure how each hidden bias affects predictions, use those derivatives to predict an error-reducing update, and compare it with the actual network change. A separate output-weight intervention checks how the output weights affect the available responses. Both the theoretical prediction and the actual trial use the same centered squared-error objective.

\subsection{Models, data and interventions}\label{app:local-protocol-new}
The small networks below let us measure every selected bias derivative across every observation input. A trial changes those biases on a copy of a saved checkpoint while holding other parameters fixed. We compare its effects with the derivative-based prediction, preserving the original network and its training trajectory.
The study uses scalar-output networks with widths $4$--$8$--$8$--$1$ and either \ac{ReLU} or \ac{GELU} in both hidden layers. Inputs are iid standard Gaussian in four dimensions; the target is $y(x)=\sin(x_1)+x_2^2/2+x_3/4$. A fixed data seed 270927 generates 512 training and 256 independent observation inputs. AdamW uses learning rates $\{0.001,0.01,0.03\}$, decays $\{0,0.01\}$, seeds $\{0,1,2\}$, batch size 64, and 120 updates. Its default moments are $(0.9,0.999)$ and its numerical epsilon is $10^{-8}$. Decay is applied to all parameters in this controlled study. The 36 trajectories are observed at updates 6, 12, 24 and 120, giving 144 checkpoints. These settings define a mechanism study separate from the benchmark's selector coefficient fitting.

At each checkpoint, the hidden preactivations supply utilization. Autodifferentiation gives $T_j=\partial f/\partial b_j$, the change in the scalar output per unit change of hidden bias $j$, for all 16 hidden biases. Subtract each derivative column's observation mean to obtain $\phi_j=T_j-\bar T_j$, and collect the centered columns in $\Phi$. Likewise, subtract the mean of target minus prediction to obtain the residual $r$. Then $Q=B^{-1}\Phi^\top\Phi$ measures the strength and overlap of output changes, while $\zeta=B^{-1}\Phi^\top r$ measures their match to the error. There are $B=256$ observations. A trial step $\eta=0.05/\sigma_{\max}(Q)$ predicts error decrease $\Delta_{\rm lin}=\eta\|\zeta\|^2-\tfrac12\eta^2\zeta^\top Q\zeta$. The actual trial adds $\eta\zeta$ to the hidden biases, with other weights fixed, and measures the centered squared-error decrease on the same observations. Centering corresponds to allowing a free scalar output intercept in both the local prediction and the realized comparison. Trials leave the ongoing training trajectory unchanged. We also record gate changes, the Gram spectrum, response energy and residual alignment.

\subsection{Checks}\label{app:local-checks-new}
Every nonconstant \ac{ReLU} coordinate tests the variance bound of Proposition~\ref{prop:response-new}; all 992 eligible checks satisfy it within numerical tolerance. For each \ac{ReLU} module, the coordinates with $u_j\ge U_\ell/2$ supply measured values of $a^2$ and $\kappa$, and all 144 modules satisfy the coordinate-count and Gram-eigenvalue bounds of Theorem~\ref{thm:adaptation-new}. A second intervention multiplies only the output weights by $\alpha\in\{0,0.5,1\}$: the hidden states and $G$ stay unchanged, while the responses $T_j$ scale by $\alpha$ and their covariance by $\alpha^2$, with zero numerical discrepancy. The same utilization can therefore produce different amounts of output variation, depending on the weights that carry it to the prediction.

Finally, the derivative-based prediction is compared with the actual finite bias update on the same observations and centered error. Beyond the medians in Table~\ref{tab:mechanism-new}, the 90th-percentile relative discrepancies are $14.51\%$ for \ac{ReLU} and $5.28\%$ for \ac{GELU}, and the update changes a median of $0.77\%$ and $1.29\%$ of the threshold states, respectively. These state changes quantify how a finite step departs from the local model fixed at the checkpoint. For \ac{GELU}, the prediction uses the autodifferentiated sensitivities, interpreted through Proposition~\ref{prop:contrast-new}.

\section{Extended selection results and robustness}\label{app:results-new}
The main tables summarize whether adding $G$ leads to better early choices. Here we examine where that gain comes from: which tasks improve, how long candidates should be observed, how many should be continued and how the coefficient affects the choice. We also change the final objective and assess uncertainty across tasks. Each comparison keeps its candidate set and early information identical between selectors. Appendix~\ref{app:reproduction-new} gives the protocols.

\subsection{Experiment-level and family effects}\label{app:experiment-results-new}
To show which tasks contribute to the overall gain, Table~\ref{tab:all-experiments-new} averages each experiment's sixteen decisions: four training fractions times four continuation counts, separating the improvements, ties and losses that a global mean hides.
\begingroup\small\setlength{\LTleft}{0pt}\setlength{\LTright}{0pt}

\begin{longtable}{@{\extracolsep{\fill}}lcccc@{}}
\caption{Experiment-level mean range regret (\%) over sixteen primary decisions per task. Gain is Evaluation minus $G$ in percentage points. Gains are computed before rounding, so a displayed $0.00$ can hide a small loss.}\label{tab:all-experiments-new}\\[4pt]
\toprule
Experiment & Configs. & Eval. & $G$ & Gain \\
\midrule
\endfirsthead
\toprule
Experiment & Configs. & Eval. & $G$ & Gain \\
\midrule
\endhead
C1: ResNet-34 / ImageNet-100 & 16 & 2.53 & \textbf{2.17} & 0.35 \\
C2: DenseNet-121 / Tiny ImageNet & 16 & 0.61 & \textbf{0.41} & 0.20 \\
C3: EfficientNet-B0 / Stanford Cars & 16 & \textbf{0.54} & 0.56 & -0.02 \\
C4: MobileNetV2 / Food-101 & 16 & \textbf{0.65} & 0.85 & -0.20 \\
M1: MLP / Fashion-MNIST & 16 & \textbf{21.24} & \textbf{21.24} & 0.00 \\
M2: MLP / CIFAR-10 & 16 & 20.99 & \textbf{12.62} & 8.37 \\
M3: MLP / UCI HAR & 16 & \textbf{1.50} & 1.50 & 0.00 \\
M4: MLP / Covertype & 16 & \textbf{0.04} & 0.84 & -0.80 \\
F1: RoBERTa / MNLI & 16 & 4.33 & \textbf{2.24} & 2.09 \\
F2: BART / XSum & 16 & \textbf{0.01} & 0.39 & -0.38 \\
F3: Pythia / PubMed & 16 & 2.62 & \textbf{2.34} & 0.28 \\
P1: LLaMA / C4 & 16 & \textbf{3.42} & 3.43 & -0.01 \\
P2: nanoGPT / WikiText-103 & 16 & \textbf{1.32} & 1.75 & -0.43 \\
P3: T5 / BookCorpus & 16 & 8.79 & \textbf{0.79} & 8.01 \\
R1: PPO / LunarLander & 16 & 1.24 & \textbf{0.21} & 1.03 \\
R2: PPO / MiniGrid DoorKey & 16 & \textbf{0.00} & \textbf{0.00} & 0.00 \\
R3: DQN / MinAtar Breakout & 16 & \textbf{4.58} & 4.89 & -0.31 \\
R4: DQN / MinAtar Seaquest & 16 & 8.29 & \textbf{3.73} & 4.56 \\
R5: SAC / HalfCheetah & 16 & 4.52 & \textbf{2.63} & 1.89 \\
R6: SAC / Hopper & 16 & 1.14 & \textbf{1.13} & 0.02 \\
V1: ViT-Tiny/16 / CIFAR-100 & 16 & \textbf{1.32} & 1.39 & -0.07 \\
V2: Swin-Tiny / Flowers-102 & 16 & 0.18 & \textbf{0.12} & 0.06 \\
V3: MobileViT-XS / Oxford Pets & 16 & \textbf{0.01} & 0.02 & 0.00 \\
\bottomrule
\end{longtable}

\endgroup

\subsection{Decision timing and continuation breadth}\label{app:prefix-new}
An early selector has two budget choices: how long to train every candidate before deciding, and how many candidates to finish. Table~\ref{tab:tau-k-new} gives each primary combination of training fraction $\tau$ and retained count K. With $K=1$, the first-ranked candidate determines the outcome. Larger retained sets can already contain the oracle even when their complete ordering differs, making small rank changes less consequential.
\begin{table}[!htb]\centering\small
\caption{All primary prefix--$K$ cells on the same 23 experiments. Every regret column is a range percentage.}
\label{tab:tau-k-new}
\begin{tabular*}{\linewidth}{@{\extracolsep{\fill}}lccccccc@{}}
\toprule
$\tau$ & $K$ & \shortstack{Eval.\\Mean} & \shortstack{G\\Mean} & \shortstack{Eval.\\\acs{CVaR}$_{25}$} & \shortstack{G\\\acs{CVaR}$_{25}$} & \shortstack{Eval.\\\acs{CVaR}$_5$} & \shortstack{G\\\acs{CVaR}$_5$} \\
\midrule
5\% & 1 & 11.12 & \textbf{7.52} & 33.03 & \textbf{26.00} & \textbf{53.49} & \textbf{53.49} \\
5\% & 3 & 7.83 & \textbf{5.69} & 28.67 & \textbf{21.22} & \textbf{50.30} & \textbf{50.30} \\
5\% & 5 & 2.06 & \textbf{2.06} & 7.90 & \textbf{7.84} & \textbf{20.73} & \textbf{20.73} \\
5\% & 10 & \textbf{0.70} & 0.70 & \textbf{2.68} & 2.68 & \textbf{8.03} & \textbf{8.03} \\
10\% & 1 & \textbf{7.62} & 8.51 & \textbf{25.39} & 27.32 & \textbf{50.65} & \textbf{50.65} \\
10\% & 3 & 5.63 & \textbf{2.41} & 20.78 & \textbf{8.82} & 50.65 & \textbf{21.18} \\
10\% & 5 & 1.29 & \textbf{0.88} & 4.95 & \textbf{3.39} & 13.66 & \textbf{9.28} \\
10\% & 10 & \textbf{0.66} & \textbf{0.66} & \textbf{2.52} & \textbf{2.52} & \textbf{7.56} & \textbf{7.56} \\
15\% & 1 & 9.93 & \textbf{5.64} & 29.07 & \textbf{16.63} & 52.70 & \textbf{27.63} \\
15\% & 3 & \textbf{2.41} & 2.51 & \textbf{7.83} & 7.99 & \textbf{14.76} & \textbf{14.76} \\
15\% & 5 & \textbf{0.90} & 0.97 & \textbf{3.47} & 3.71 & 9.61 & \textbf{9.02} \\
15\% & 10 & 0.76 & \textbf{0.73} & 2.90 & \textbf{2.79} & \textbf{8.36} & \textbf{8.36} \\
20\% & 1 & 8.10 & \textbf{3.91} & 25.77 & \textbf{9.69} & 49.01 & \textbf{16.90} \\
20\% & 3 & 2.67 & \textbf{2.37} & 8.14 & \textbf{7.69} & \textbf{14.93} & \textbf{14.93} \\
20\% & 5 & 0.87 & \textbf{0.85} & 3.33 & \textbf{3.27} & 9.79 & \textbf{9.02} \\
20\% & 10 & \textbf{0.00} & \textbf{0.00} & \textbf{0.00} & \textbf{0.00} & \textbf{0.00} & \textbf{0.00} \\
\bottomrule
\end{tabular*}

\end{table}
Table~\ref{tab:temporal-new} extends the fixed score across training: all four primary prefixes favor $G$ in mean, while Evaluation gives smaller mean regret from 30\% onward. As training progresses, the recorded evaluation contains increasingly direct evidence of achieved task performance, reducing the value of an additional structural ranking.
\begin{table}[!htb]\centering\small
\caption{Additional training prefixes averaged over $K=1,3,5,10$. The 1\% and 2\% rows have 22-task support; later rows have 23 tasks. R1 has no evaluation record by 2\% of training.}
\label{tab:temporal-new}
\begin{tabular*}{\linewidth}{@{\extracolsep{\fill}}lccc@{\hspace{2.5em}}lccc@{}}
\toprule
Prefix & Tasks & Evaluation & $G$ & Prefix & Tasks & Evaluation & $G$ \\
\cmidrule(r{1.25em}){1-4}\cmidrule(l{0em}){5-8}
1\% & 22 & 19.42 & \textbf{18.88} & 20\% & 23 & 2.91 & \textbf{1.78} \\
2\% & 22 & 18.84 & \textbf{18.65} & 30\% & 23 & \textbf{1.76} & 2.16 \\
5\% & 23 & 5.43 & \textbf{3.99} & 45\% & 23 & \textbf{0.89} & 1.36 \\
10\% & 23 & 3.80 & \textbf{3.12} & 60\% & 23 & \textbf{0.79} & 1.25 \\
15\% & 23 & 3.50 & \textbf{2.46} & 75\% & 23 & \textbf{0.72} & 1.20 \\
\bottomrule
\end{tabular*}

\end{table}

\subsection{Signal aggregation and coefficient sensitivity}\label{app:weights-new}\label{app:aggregation-new}
The selector depends on how we summarize the module values and how much weight we give that summary. We first vary the coefficient of $G$ while keeping all other inputs fixed. We then compare different summaries at weight $1/2$ and state the coefficients selected for the controls.
Table~\ref{tab:weights-new} places the fixed $1/2$ rule within a wider exploratory sweep. It attains the smallest mean, $2.84\%$, on this finalized task scope. The primary score changes 180 retained sets, improves 33 realized regrets and worsens 24. Smaller coefficients provide milder interventions; stronger corrections eventually increase mean regret. The chosen half-weight score is applied uniformly in every main comparison.
\begin{table}[!htb]\centering\small
\caption{Coefficient sensitivity on the same 368 cells. Regrets are range percentages. Sets counts changed retained sets; wins/losses count strict regret changes versus Evaluation.}
\label{tab:weights-new}
\begin{tabular*}{\linewidth}{@{\extracolsep{\fill}}lccccccc@{}}
\toprule
$\lambda$ & Mean & \acs{CVaR}$_{25}$ & \acs{CVaR}$_5$ & Worst & Sets & Wins & Losses \\
\midrule
$0$ & 3.91 & 15.09 & 41.89 & \textbf{69.30} & 0 & 0 & 0 \\
$1/8$ & 3.72 & 14.35 & 39.17 & \textbf{69.30} & 25 & 2 & 0 \\
$1/4$ & 3.25 & 12.53 & 34.76 & \textbf{69.30} & 66 & 14 & 3 \\
$1/3$ & 3.06 & 11.81 & 32.63 & \textbf{69.30} & 101 & 22 & 9 \\
$1/2$ & \textbf{2.84} & \textbf{10.94} & 31.27 & \textbf{69.30} & 180 & 33 & 24 \\
$2/3$ & 3.07 & 11.66 & 31.64 & 89.21 & 242 & 49 & 52 \\
$3/4$ & 3.00 & 11.38 & \textbf{30.42} & 89.21 & 256 & 57 & 56 \\
$1$ & 4.99 & 18.90 & 55.29 & 100.00 & 289 & 62 & 87 \\
$3/2$ & 8.28 & 31.15 & 80.14 & 100.00 & 315 & 65 & 120 \\
$2$ & 10.36 & 38.22 & 87.87 & 100.00 & 329 & 66 & 143 \\
\bottomrule
\end{tabular*}

\end{table}
Table~\ref{tab:level-ablation-new} changes the summary while using identical module values and seed groups. The arithmetic mean rewards larger module utilizations. The geometric mean also favors balance when that arithmetic mean is fixed. At coefficient $1/2$, their mean regrets are $3.37\%$ and $2.84\%$. A balance-only diagnostic, the logarithm of arithmetic mean divided by geometric mean, reaches $2.91\%$: it is zero for equal module values and increases with their disparity, without rewarding a higher common utilization level. $G$ combines level and balance in the single scalar interpreted in Section~\ref{sec:theory-new}.
\begin{table}[!htb]\centering\small
\caption{Aggregation sensitivity on 368 cells. Each policy contains Evaluation plus one half of the oriented diagnostic rank. Higher means receive better ranks; the log AM/GM comparator favors smaller values.}
\label{tab:level-ablation-new}\label{tab:utilization-new}
\begin{tabular*}{\linewidth}{@{\extracolsep{\fill}}lcccc@{}}
\toprule
Score & Mean (\%) & \acs{CVaR}$_{25}$ & \acs{CVaR}$_5$ & Worst (\%) \\
\midrule
Evaluation & 3.91 & 15.09 & 41.89 & \textbf{69.30} \\
Arithmetic mean & 3.37 & 12.87 & 37.11 & 91.18 \\
Geometric mean & \textbf{2.84} & \textbf{10.94} & \textbf{31.27} & \textbf{69.30} \\
Log AM/GM & 2.91 & 11.05 & 31.38 & \textbf{69.30} \\
\bottomrule
\end{tabular*}

\end{table}
Each control uses the auxiliary score $\pi(e)+\lambda\pi(\chi)$ for its diagnostic value $\chi$, oriented as in the main comparison, and selects, on its support, the coefficient with smallest mean regret over $\lambda\in\{0,1/8,1/4,1/3,1/2,2/3,3/4,1\}$. Geometric utilization selects $1/2$, the coefficient used throughout. Gradient norm and update-to-weight select zero, which recovers Evaluation; parameter and update norms select $1/4$ and $1/2$. Best-prefix rank combined with Evaluation selects $1/4$, and the extrapolation combination selects $1/3$. Table~\ref{tab:main-new} reports these full-support optima. Table~\ref{tab:matched-new} recomputes the coefficients and the $G$ values on the 17- or 11-task overlap of each partially recorded diagnostic, so the two tables use different task collections.

\subsection{Coefficient transfer across tasks and families}\label{app:transfer}
The sweep in Table~\ref{tab:weights-new} uses all tasks to compare weights. Table~\ref{tab:transfer-new} asks instead whether a coefficient chosen on other tasks works on the task being evaluated. For a held-out experiment, choose the weight with smallest mean regret on the other 22 experiments, then apply it to that experiment's sixteen cells. Repeat for every experiment. For a held-out family, choose using the other four families and evaluate on all tasks in the excluded family. These rows assess the adaptive tuning procedure; the fixed-score result remains Eq.~\eqref{eq:primary-new}. Cross-family selection gives mean $3.41\%$ for $G$ versus $3.68\%$ for extrapolation. Table blocks bold the lowest regret in each column within the same held-out procedure.
\begin{table}[!htb]\centering\small
\caption{Held-out coefficient selection on full coverage. Every held-out unit uses the coefficient selected on other units. Each score adds the rank of the named diagnostic to Evaluation, using the transferred coefficient. Each row contains 368 decisions; regrets are range percentages.}
\label{tab:transfer-new}
\begin{tabular*}{\linewidth}{@{\extracolsep{\fill}}lccccc@{}}
\toprule
Held out & Diagnostic & Mean & \acs{CVaR}$_{25}$ & \acs{CVaR}$_5$ & Worst \\
\midrule
Task & Arithmetic mean of $U$ & 3.60 & 13.75 & 37.03 & \textbf{69.30} \\
Task & Best prefix & 4.08 & 15.73 & 43.63 & \textbf{69.30} \\
Task & Extrapolation & 3.45 & 13.23 & \textbf{36.14} & \textbf{69.30} \\
Task & $G$ (geometric mean) & \textbf{3.42} & \textbf{13.15} & 38.31 & 89.21 \\
Task & Grad norm & 4.15 & 15.97 & 44.23 & \textbf{69.30} \\
Task & Parameter norm & 4.41 & 17.02 & 47.40 & 84.24 \\
Task & Update norm & 4.30 & 16.47 & 48.32 & 89.21 \\
Task & Update/weight & 4.78 & 18.47 & 54.93 & 95.86 \\
\addlinespace[3pt]\midrule\addlinespace[3pt]
Family & Arithmetic mean of $U$ & 4.30 & 16.30 & 44.70 & 100.00 \\
Family & Best prefix & 3.91 & 15.08 & 41.42 & \textbf{69.30} \\
Family & Extrapolation & 3.68 & 14.05 & \textbf{36.11} & 70.38 \\
Family & $G$ (geometric mean) & \textbf{3.41} & \textbf{13.12} & 37.50 & 89.21 \\
Family & Grad norm & 4.46 & 17.21 & 48.46 & 89.21 \\
Family & Parameter norm & 5.83 & 22.45 & 66.90 & 95.86 \\
Family & Update norm & 5.56 & 21.20 & 63.54 & 100.00 \\
Family & Update/weight & 6.00 & 23.14 & 68.84 & 100.00 \\
\bottomrule
\end{tabular*}

\end{table}

\subsection{Objective robustness}\label{app:seed-targets-new}\label{app:objective-robustness-new}
We next check whether the same early choices still look better when their final outcome is judged differently, changing the seed summary or checkpoint used to define full-budget success, while preserving every early decision. Each new target has its own oracle and candidate range, used identically for both selectors. Replacing the mean over seeds by the median or the worst seed preserves the advantage: mean regret is $3.99\%$ versus $2.93\%$ for the median and $4.57\%$ versus $3.60\%$ for the worst seed, with lower tail averages for $G$ in both cases; under the worst-seed target, the largest regret is $77.78\%$ for $G$ versus $72.96\%$ for Evaluation.
To test whether the conclusion depends on choosing the best checkpoint as the oracle, Table~\ref{tab:objective-robustness-new} keeps the early decisions fixed and evaluates their retained configurations using other terminal definitions. Last within budget uses the final recorded evaluation at or before the budget; final checkpoint uses the run's recorded final evaluation, including any recorded overshoot. Each target is oriented and averaged over the same three seeds. Each has its own oracle and candidate range, shared by the policies. The mean advantage persists; the larger regret values describe a different objective rather than a rescaling of the original decisions.

An early search can also preserve a good checkpoint from a candidate it later discards. The global-incumbent variant allows this: its returned value is the better of the retained configurations' best full-budget objective and any already observed checkpoint measured with the oracle metric. Available checkpoints are those recorded at or before the selection cutoff. Language uses full-validation losses here, distinct from the validation subsets used for early ranking. Mean regret is $3.83\%$ for Evaluation and $2.84\%$ for $G$.

\begin{table}[!htb]\centering\small
\caption{Objective robustness on the same 368 decisions. Early scores are fixed; terminal objectives and their candidate ranges are recomputed. Entries are range-regret percentages. Bold identifies the better value within each objective.}
\label{tab:objective-robustness-new}
\begin{tabular*}{\linewidth}{@{\extracolsep{\fill}}llcccc@{}}
\toprule
Objective & Score & Mean & \acs{CVaR}$_{25}$ & \acs{CVaR}$_5$ & Worst \\
\midrule
Best within budget & Evaluation & 3.91 & 15.09 & 41.89 & \textbf{69.30} \\
Best within budget & $G$ & \textbf{2.84} & \textbf{10.94} & \textbf{31.27} & \textbf{69.30} \\
\addlinespace
Last within budget & Evaluation & 7.14 & 27.47 & 65.30 & \textbf{93.17} \\
Last within budget & $G$ & \textbf{5.94} & \textbf{22.82} & \textbf{58.95} & \textbf{93.17} \\
\addlinespace
Final checkpoint & Evaluation & 7.14 & 27.46 & 65.30 & \textbf{93.17} \\
Final checkpoint & $G$ & \textbf{5.94} & \textbf{22.82} & \textbf{58.95} & \textbf{93.17} \\
\addlinespace
Global grid incumbent & Evaluation & 3.83 & 14.77 & 40.33 & \textbf{69.30} \\
Global grid incumbent & $G$ & \textbf{2.84} & \textbf{10.94} & \textbf{31.27} & \textbf{69.30} \\
\addlinespace
\bottomrule
\end{tabular*}

\end{table}

\acs{LC-PFN}, specified in Appendix~\ref{app:comparators}, reaches mean regret $7.82\%$ under the main best-within-budget oracle. It forecasts the recorded terminal signal, while the benchmark evaluates the best observed objective; the last-checkpoint robustness check gives means $11.87\%$ for \acs{LC-PFN} and $5.94\%$ for $G$.

\subsection{Task-level uncertainty and influence}\label{app:uncertainty-new}
To quantify how much the average gain depends on the particular collection of tasks, we resample whole experiments, keeping all sixteen decisions from each task together. This avoids treating correlated decisions from one experiment as independent observations. We also remove tasks in turn to measure their influence on the mean.
Table~\ref{tab:uncertainty-new} compares 95\% intervals on the same 23 paired experiment means. The relative gain is $(\bar R_E-\bar R_G)/\bar R_E$. Bootstrap variants resample paired tasks 50,000 times with seed 20260926 and recompute this denominator on every draw. The Student interval for the absolute gain uses the sample standard error of the 23 task differences; its relative counterpart uses the delta method, including covariance with the reference mean. They are intervals for different statistical quantities.

The paired sign-flip test (100,000 assignments), the Wilcoxon signed-rank test and the task sign test are reported in Section~\ref{sec:robustness}, together with the leave-one-experiment-out range. Percentile and BCa intervals have positive lower endpoints, as does the relative delta-method interval; the absolute Student interval includes zero, because its symmetric standard-error approximation permits gains of either sign at 95\% confidence.
\begin{table}[!htb]\centering\small
\caption{Paired experiment-level uncertainty at 95\% confidence. Absolute gain is in range-regret percentage points; relative gain is a percentage of mean Evaluation regret. The last row uses Student inference for the absolute difference and delta-method Student inference for the ratio.}
\label{tab:uncertainty-new}
\begin{tabular*}{\linewidth}{@{\extracolsep{\fill}}lcccc@{}}
\toprule
Procedure & \multicolumn{2}{c}{Gain (pp)} & \multicolumn{2}{c}{Relative gain (\%)} \\
 & Lower 95\% & Upper 95\% & Lower 95\% & Upper 95\% \\
\midrule
Percentile bootstrap & 0.18 & 2.18 & 6.55 & 47.96 \\
BCa bootstrap & 0.33 & 2.52 & 5.83 & 47.23 \\
Student / delta method & -0.02 & 2.16 & 5.70 & 49.11 \\
\bottomrule
\end{tabular*}

\end{table}
The two largest task-level gains, CIFAR-10/\acs{MLP} and T5/BookCorpus, contribute $66.47\%$ of the net gain. Omitting both as an influence check leaves mean gain $0.39$ percentage points, or $13.74\%$ relative to Evaluation on the other 21 experiments. Their contribution explains the heterogeneity of effect sizes while the full 23-task scope remains the primary benchmark.

\end{document}